\documentclass{article} 
\usepackage{iclr2027_conference,times}

\usepackage{amsmath,amsfonts,bm}

\def\eqref#1{equation~\ref{#1}}

\def\1{\bm{1}}

\DeclareMathAlphabet{\mathsfit}{\encodingdefault}{\sfdefault}{m}{sl}
\SetMathAlphabet{\mathsfit}{bold}{\encodingdefault}{\sfdefault}{bx}{n}

\usepackage{hyperref}
\usepackage{url}
\usepackage{amsmath,amssymb}
\usepackage{booktabs}
\usepackage{graphicx}
\usepackage{array}
\usepackage{multirow}
\usepackage{colortbl}
\usepackage{float}
\usepackage{placeins}
\usepackage{hyperref}
\usepackage{url}
\usepackage{xspace}
\usepackage{graphicx}
\usepackage{wrapfig}
\usepackage{xcolor}
\usepackage{booktabs}
\title{AskLight: Grounding Active-Light Reasoning for Multi-Illuminant White Balance}

\author{
{\small
\textbf{Yang Cheng}$^{1,2}$,
\textbf{Shuhong Liu}$^{3}$,
\textbf{Marcos V. Conde}$^{4}$,
\textbf{Lin Gu}$^{5}$,
\textbf{Cheng Wang}$^{6}$,
\textbf{Ziteng Cui}$^{1}$\thanks{Corresponding author.}%
}\\[4pt]
{\small
$^{1}$The Hong Kong University of Science and Technology (Guangzhou)
}\\[1pt]
{\small
$^{2}$Shanghai Jiao Tong University
\qquad
$^{3}$The University of Tokyo
}\\[1pt]
{\small
$^{4}$University of W\"urzburg
\quad
$^{5}$Tohoku University
\quad
$^{6}$University of East Anglia
}\\[5pt]
{\footnotesize
\begin{tabular}{@{}l@{\qquad}l@{}}
\texttt{yangcheng58@sjtu.edu.cn}
&
\texttt{s-liu@mi.t.u-tokyo.ac.jp}\\
\texttt{Marcos.Conde-Osorio@uni-wuerzburg.de}
&
\texttt{lin@tohoku.ac.jp}\\
\texttt{Cheng.C.Wang@uea.ac.uk}
&
\texttt{zitengcui@hkust-gz.edu.cn}
\end{tabular}
}
}
\newcommand{\asklight}{\textsc{AskLight}}

\definecolor{bestrose}{HTML}{F1B5CA}
\definecolor{secondpink}{HTML}{F9DDE7}
\newcommand{\bestresult}[1]{\cellcolor{bestrose}\textbf{#1}}
\newcommand{\secondresult}[1]{\cellcolor{secondpink}#1}
\newcommand{\thirdresult}[1]{#1}

\newcommand{\dataset}{Infinigen-Light\xspace}

\colorlet{bestcolor}{bestrose}
\colorlet{secondcolor}{secondpink}

\iclrfinalcopy 
\begin{document}

\maketitle

\begin{abstract}

Multi-illuminant white balance requires a spatially varying illumination estimate, but visible light sources poorly indicate the actual illumination: they may be switched off, miss sources outside the view, or share a region with other sources.
We present \textbf{AskLight}, which connects semantic source reasoning to continuous illumination decomposition through an explicit source-to-region representation. A shared vision–language model (VLM) classifies detected proposals, then revises the active inventory by removing false actives, adding missed-visible or hidden hypotheses, and associating every retained hypothesis with a dominant illumination region. These relations initialize a variable-cardinality set of illuminant colors and spatial priors, which a recurrent decomposition backend refines into mixture weights and candidate chromaticities through differentiable physical composition. A central obstacle is that no real dataset provides per-source supervision of which sources are active, which are visible, and where each one casts light. We therefore introduce \textbf{Infinigen-Light}, a procedurally rendered multi-illuminant dataset with per-source annotations of activity, visibility, and region influence, which makes active-light reasoning both learnable and separately evaluable from final white balance accuracy. By grounding each illuminant candidate in an explicit source hypothesis rather than an unstructured slot or a global estimate, our method achieves the lowest mean illumination error on Infinigen-Light, LSMI, and MIIW, reducing the LSMI illumination error by 16.8\% over the strongest baseline. The source code could be soon released in https://github.com/YangCheng58/AskLight
\end{abstract}

\section{Introduction}

Consider a caf\'e at dusk. Daylight enters through a window, warm pendant lamps illuminate the counter, and an unseen source contributes light from an adjacent room. A camera records the combined illumination, so the same nominally neutral surface can exhibit different color casts across the image~\citep{WB_ICCV95}. Correcting this scene requires more than a global white point: the camera must estimate how the illuminant chromaticity varies spatially. Multi-illuminant datasets and decomposition models explicitly address this setting~\citep{kim2021lsmi,kim2024aid}.

\begin{figure}[t]
    \centering
    \includegraphics[width=\linewidth]{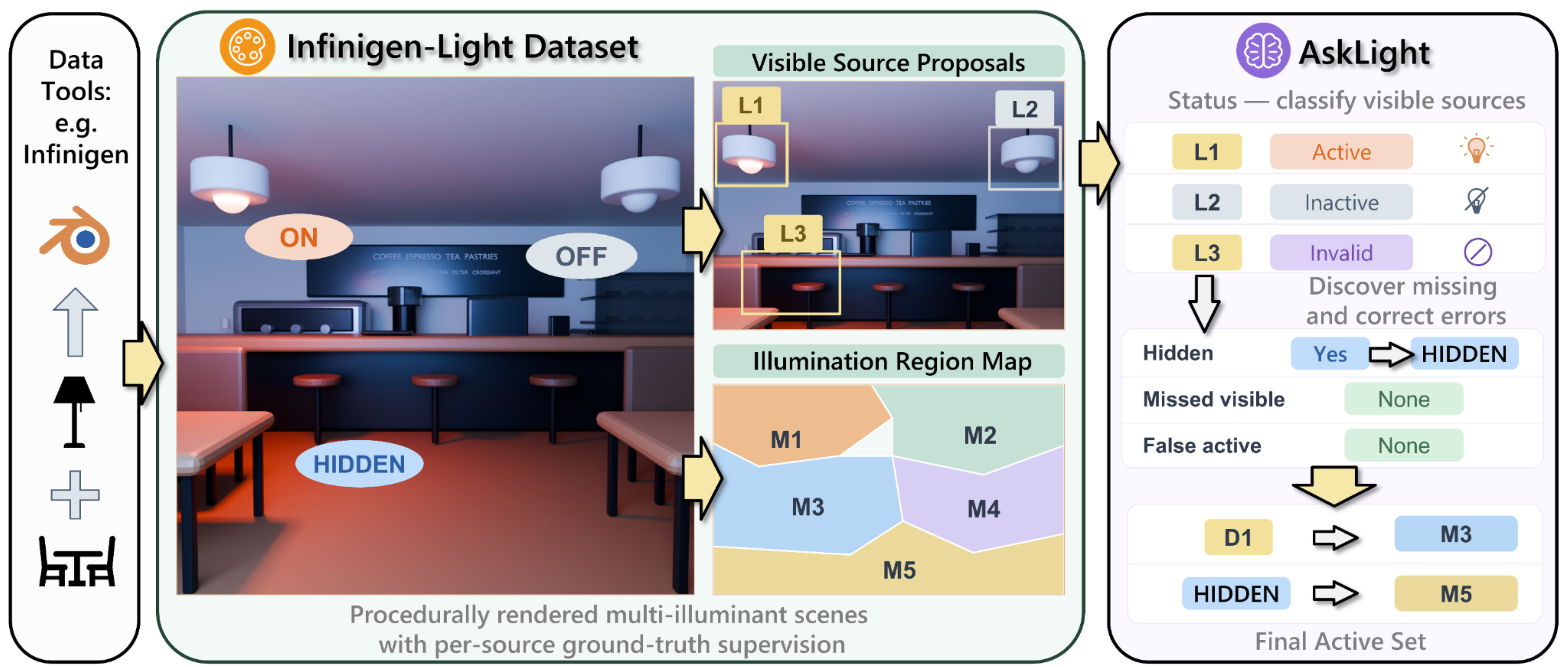}
    \vspace{-5mm}
    \caption{Overview of \textbf{Infinigen-Light} dataset and \textbf{AskLight}. \textbf{\textit{Left}}: Infinigen-Light provides procedurally rendered multi-illuminant scenes with per-source annotations of activity, visibility, and illumination region. \textbf{\textit{Right}}: AskLight classifies visible sources, revises the active-source inventory, and associates each source with a dominant region.}
    \label{fig:overview}
    \vspace{-3mm}
\end{figure}

The relevant question is not \emph{which objects look like lights?} but \emph{which sources explain the illumination reaching the scene?} A visible source may be off, a source may illuminate the scene from outside the view, and an illumination region may be shared by several sources or split across disconnected surfaces. Treating detections, regions, and illuminant components as interchangeable therefore imposes an inappropriate correspondence.

Photometric methods and vision--language models (VLMs) offer complementary evidence. Gray-Pixel statistics provide image-derived illuminant cues without requiring source visibility~\citep{qian2019gray}, whereas VLMs use scene context and object appearance to make structured judgments. However, VLM perception of fine image attributes is not uniformly reliable~\citep{wu2024qbench}, so asking a VLM to directly output camera-space illuminant RGB would place the numerical burden on the least constrained part of the system. Recent VLM-guided color constancy instead uses qualitative feedback to refine a global white point~\citep{li2026vlmcc}; our focus is different: a variable set of simultaneous source hypotheses and their spatial influence.

\begin{wrapfigure}{l}{0.48\linewidth}
    \vspace{-8pt}
    \centering
    \includegraphics[width=\linewidth]{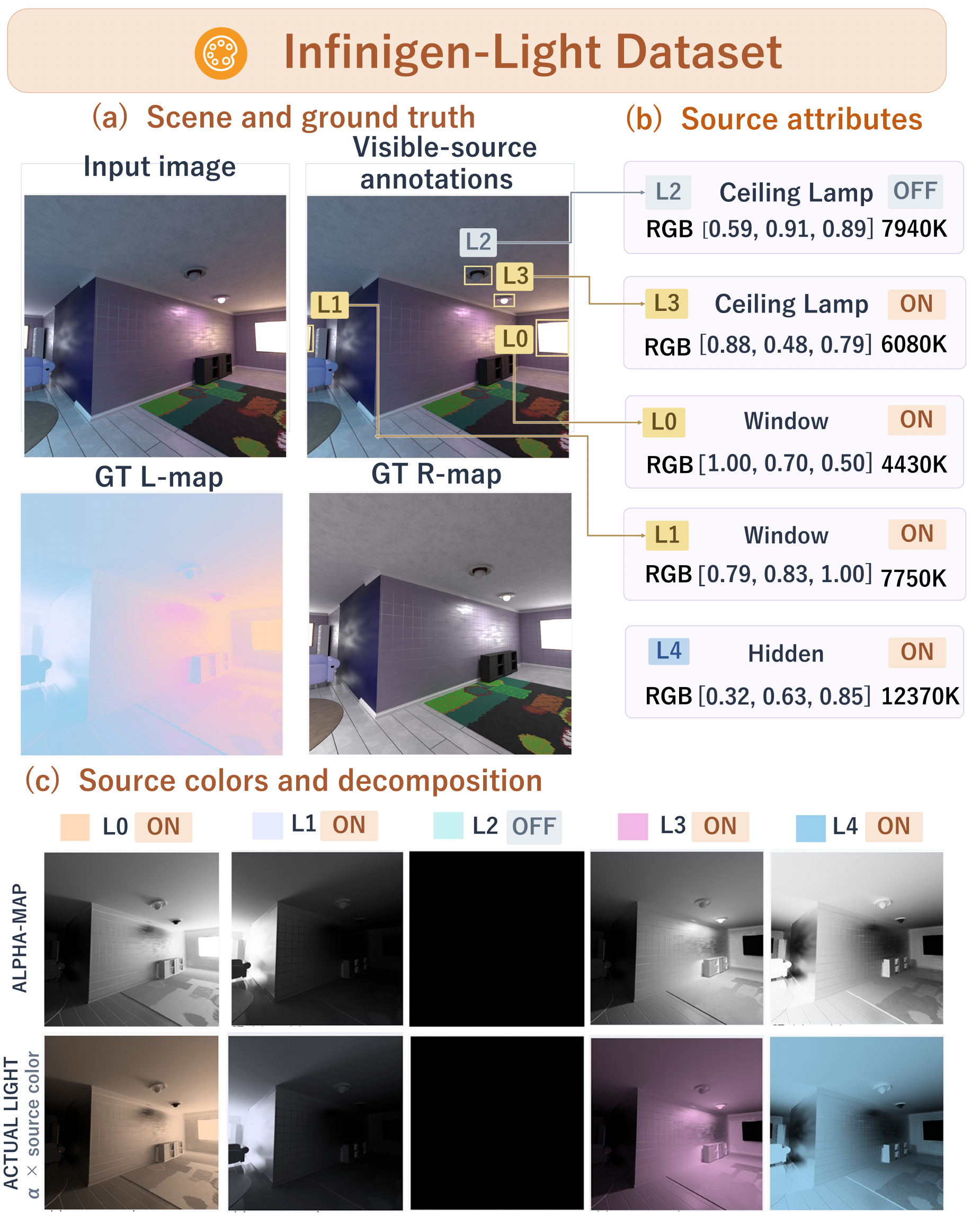}
    \vspace{-6pt}
    \caption{
        \textbf{Infinigen-Light dataset.}
        (a) Annotated input and targets $L$, $R$.
        (b) Source attributes.
        (c) Source contributions.}
    \label{fig:infinigen_light}
    \vspace{-15pt}
\end{wrapfigure}

Learning this form of reasoning requires supervision connecting source semantics to spatial illumination, which a target illumination field alone does not provide~\citep{kim2021lsmi}. We therefore introduce \textbf{\dataset} (Fig.~\ref{fig:overview} left), a synthetic multi-illuminant dataset procedurally rendered from Infinigen-Indoor scenes~\citep{infinigen2023infinite,infinigen2024indoors}, pairing mixed-illumination images and white-balanced targets with per-source annotations of activity, visibility, and spatial contribution. Crucially, its contribution maps tie each source to its spatial influence, allowing source to region supervision to be derived from illumination regions rather than source locations (see Fig.~\ref{fig:infinigen_light}). This makes \dataset{} a resource for both learning active-light reasoning and evaluating source understanding separately from final white balance accuracy.

Building on this supervision, we introduce \textbf{AskLight}, which uses a source-to-region representation as the interface between semantic reasoning and photometric estimation. A shared VLM first classifies frozen detector proposals as \texttt{ACTIVE}, \texttt{INACTIVE}, or \texttt{INVALID}, then revises the inventory: removing false actives, supplementing missed-visible and hidden-source hypotheses, and assigning each retained hypothesis to a dominant region. Region assignment is many-to-one and refers to source influence rather than lamp location. A deterministic module then turns these discrete relations into candidate colors and soft priors, which a shared recurrent backend refines into spatial weights and chromaticities through differentiable physical composition, yielding a spatially varying illumination field for multi-illuminant white balance.

Our contributions are threefold.
\begin{itemize}
    \item Formulating active-light reasoning as inventory revision and source-to-region association, we separate source validity, visibility, and spatial illumination support.
    \item We introduce \textbf{\dataset}, a procedurally rendered multi-illuminant dataset with per-source activity, visibility, and region-influence annotations that real datasets cannot provide, making active-light reasoning both learnable and separately evaluable from final white balance accuracy.
    \item We propose \textbf{AskLight}, a VLM that uses the source-to-region representation to initialize a variable-cardinality recurrent decomposition that jointly refines spatial mixtures and illuminant chromaticities, achieving state-of-the-art (SOTA) multi-illuminant white balance on both synthetic and real-world benchmarks.
\end{itemize}

\section{Related Work}

\paragraph{Statistical and learned color constancy.}
Color constancy estimates the scene illuminant so that captured colors can be corrected toward a canonical appearance~\citep{gijsenij2011survey}. Classical statistical methods rely on low-level assumptions such as Grey-World, White-Patch, and their higher-order Grey-Edge extensions~\citep{buchsbaum1980grayworld,vandeweijer2007edge}. Learning-based estimators improve accuracy: like FFCC~\citep{barron2017ffcc} performs frequency-domain inference,
 FC4~\citep{hu2017fc4} learns confidence-weighted feature pooling, and CNN-based regressors directly predict the illuminant~\citep{bianco2015cnncc}.
Cross-camera approaches further address sensor dependence, with C5~\citep{afifi2021c5} adapting convolutional filters from image content and CCMNet~\citep{kim2025ccmnet} using calibrated color correction matrices. A few methods further address color constancy specifically in nighttime scenes~\citep{lee2026rl,Night_CC}. These methods provide useful baselines, but a global estimator is not inherently a dense multi-illuminant model, and its pixel-wise adaptation must be specified rather than assumed.

\paragraph{Multi-illuminant white balance correction.}
While existing color constancy studies address predominantly outdoor scenes: Cube+ \citep{cube+}, time-aware white balancing\citep{Time-AWARE}, and pure-color scenes:PolyU Pure Color V1/V2\citep{PURE1,PURE2}, multi-illuminant settings require spatially varying illumination estimation.Early methods extend low-level statistics locally: Gray-Pixel, retinex-style cues, and radiance clustering methods estimate spatially varying illumination from local image statistics~\citep{gu2014segmentation,grey-pixel-1,qian2019gray}. Learning-based methods later added dedicated data and models: LSMI~\citep{kim2021lsmi} provides RAW observations with dense mixed-illumination supervision, and AID~\citep{kim2024aid} represents illuminants as slots combined with spatial weights.  IFFCC~\citep{wei2025iffcc} extends FFCC to spatial illumination via integral histograms, and nonlinear preset fusion operates in rendered sRGB rather than linear RGB~\citep{serrano2025fusion}. A perception-inspired learnable HSI color space has also been proposed for post-ISP white balance editing~\citep{cheng2026lhsi}. Prior methods treat illuminants as anonymous components; AskLight instead grounds each in a source hypothesis and the region it lights.

\paragraph{VLMs for color and illumination understanding.}
Recent work probes how well VLMs perceive low-level color and lighting attributes. Benchmarks such as Q-Bench~\citep{wu2024qbench}, Q-Instruct~\citep{wu2024qinstruct}, and ColorBench~\citep{liang2025colorbench} reveal persistent gaps in fine-grained color and lightness perception, and Sun~et~al.~\citep{sun2025perceptual} report similar instability for color constancy under varying illumination. Other work uses VLMs to reason about photometric attributes~\citep{wang2025cd}, or drive color and tone editing~\citep{dutt2025monetgpt,lin2025jarvisart,yao2026photoagent}. Most related to us, VLM-CC~\citep{li2026vlmcc} recasts single-illuminant color constancy as iterative VLM-guided feedback, yet remains limited to a global uniform correction. We extend this paradigm to multi-illuminant scenes, where the VLM grounds source hypotheses in illumination regions to guide a pixel-wise illumination field.

\begin{figure}[!t]
    \centering
\includegraphics[width=0.90\linewidth]{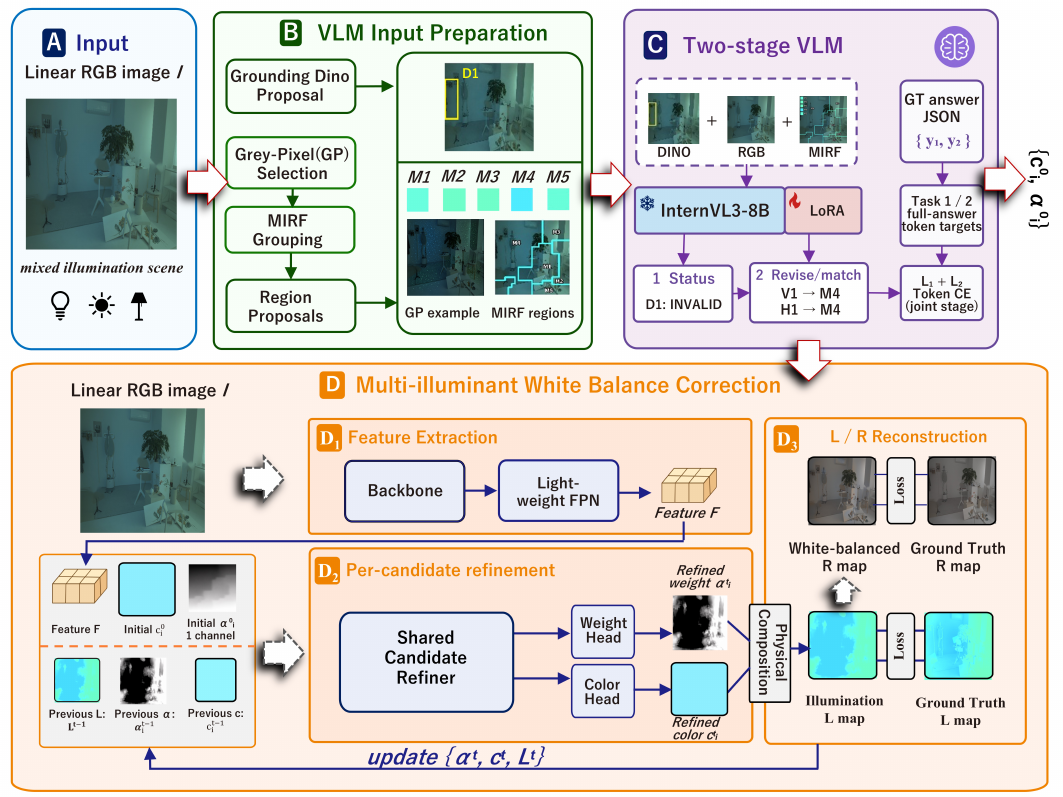}
    \vspace{-2mm}
    \caption{
   \textbf{Overview of AskLight.}
   (A) Linear RGB input.
   (B) Visible-source proposals and coarse illumination regions.
   (C) A shared VLM classifies proposals (Task~1) and revises the source inventory with region associations (Task~2).
   (D) Each retained source initializes one candidate: (D$_1$) feature extraction, (D$_2$) three-round refinement of mixture weights and chromaticities, and (D$_3$) composition of illumination $L$ and white-balanced output $R$.
}
    \label{fig:method}
    \vspace{-5mm}
\end{figure}

\section{Infinigen-Light Dataset}
\label{sec:infinigen_light}

\paragraph{Controlled rendering.}

To complement existing synthetic indoor datasets~\citep{roberts2021hypersim,li2021openrooms} with dedicated supervision for multi-illuminant white balance, \textsc{Infinigen-Light} provides source-level supervision for multi-illuminant reasoning (see Fig.~\ref{fig:infinigen_light}). We construct it from procedurally generated Infinigen Indoors scenes~\citep{infinigen2024indoors}, each containing $3$--$5$ registered light sources. We render multiple lighting states by changing which sources are switched on, while keeping the scene geometry, camera, source placement, source colors, and source powers fixed, varying only the active-source configuration. Unregistered illumination and environment emission are disabled. The mixed image $I$ is rendered directly under each active-source configuration rather than synthesized from source-isolated renders.

\paragraph{Source-level supervision.}
Each source $m$ is annotated with its type, linear-RGB color, activity state, visibility, visible-source bounding box, and dense contribution map $\alpha$. The contribution map describes where the source casts light rather than where its source is located. Each lighting state (i.e., a specific configuration of active and inactive light sources in the scene) additionally provides the dense illumination target $L$ and white-balanced reference $R$. These annotations provide the supervision used for visible-source status reasoning and source-to-region grounding in  Sec.~\ref{sec:vlm_reasoning}. All lighting states from the same scene are assigned to the same split. Detailed rendering, target construction, and quality-control procedures are provided in Appendix~\ref{app:infinigen_light}.
\vspace{=2mm}





\section{AskLight}
\label{sec:asklight}
\vspace{=2mm}
 
Given a linear RGB image $I$, AskLight models the illumination $L$ at each pixel $p$ as a mixture of $N$ illuminant candidates and recovers the white-balanced image $R$:
\begin{equation}
R(p)=\frac{I(p)}{L(p)+\epsilon},
\qquad
L(p)=\sum_{i=1}^{N}\alpha_i(p)\,c_i,
\label{eq:illumination_composition}
\end{equation}
where $c_i=[r_i,1,b_i]^\top$ is the green-normalized chromaticity of candidate $i$, and the mixture weights satisfy $\alpha_i(p)\geq0$ and $\sum_i\alpha_i(p)=1$.

AskLight decides how many candidates there are and where each one starts by reasoning about light sources: each \emph{source} retained by the VLM yields one \emph{candidate} $(c_i,\alpha_i)$. In Fig.~\ref{fig:method}, the VLM judges the detected proposal $D_1$ invalid, adds a missed visible source $V_1$ and a hidden source $H_1$, and links both to the same illumination region; the two resulting candidates are initialized from that region and refined by a recurrent network into $L$. Sec.~\ref{sec:vlm_reasoning} covers source reasoning (Fig.~\ref{fig:method}(B,\,C)), Sec.~\ref{sec:recurrent_wb} the decomposition (Fig.~\ref{fig:method}(D)), and Sec.~\ref{sec:loss} the losses.
 

\subsection{Active-Light Reasoning}
\label{sec:vlm_reasoning}
 
\paragraph{Input preparation.}
Two annotated views are prepared for the VLM (Fig.~\ref{fig:method}(B)). A frozen Grounding DINO~\citep{liu2024grounding} detects visible-source proposals $\{D_j\}$ and numbers them. At the same time, Gray-Pixel (GP) selection~\citep{qian2019gray} extracts local illuminant cues from the linear RGB image, and a procedure inspired by the Multi-Illuminant Random Field (MIRF)~\citep{beigpour2014crf} groups these cues with spatial regularization into coarse illumination regions $\{M_k\}$. Overlaying the numbered proposals, or the region boundaries and identifiers, on the preview gives the \emph{proposal view} and the \emph{region view}.
 
\paragraph{Task~1: visible-source status.}
A single InternVL3-8B~\citep{zhu2025internvl3} performs both tasks with shared parameters and task-specific inputs (Fig.~\ref{fig:method}(C)). We freeze its pretrained weights and train Low-Rank Adaptation (LoRA)~\citep{hu2022lora} adapters in the vision and language branches, together with the vision--language projector. Given the preview and the proposal view, Task~1 labels each proposal as \texttt{ACTIVE} (illuminating), \texttt{INACTIVE} (switched off), or \texttt{INVALID} (false or redundant). For the scene in Fig.~\ref{fig:method}, it outputs
\begin{center}\small
\verb|{"sources": [{"id": "D1", "status": "INVALID"}]}|
\end{center}
The predicted statuses are drawn on the preview as a \emph{status view} and passed to Task~2.
 
\paragraph{Task~2: inventory revision and region association.}
Given the preview, the Task~1 outputs, and the region view, Task~2 removes false actives, adds missed visible ($V_i$) and hidden or out-of-view ($H_i$) sources, and links each retained source to the region it lights most:
\begin{center}\small
\verb|{"active": [], "extra": [["V1", "M4"], ["H1", "M4"]]}|
\end{center}
Several sources may share a region, as $V_1$ and $H_1$ do here, and the number of entries in \texttt{active} and \texttt{extra} gives the candidate count $N$.
 
\paragraph{Source-grounded candidate initialization.}
Each retained source initializes one candidate (left of Fig.~\ref{fig:method}(D)). We collect Gray Pixels within its assigned region and spatially cluster them when multiple sources share the region. Each group provides an initial color $c_i^{(0)}$ (normalized to $G=1$) and a mean position $\mu_i$ that centers its Gaussian prior; if too few Gray Pixels are available, we use the region color and centroid. The initial weight map combines the Gaussian spatial prior with the blurred region mask and is normalized across candidates, allowing each candidate to retain a nonzero contribution outside its assigned region.
 
\begin{figure}[t]
    \centering
    \includegraphics[width=0.9\linewidth]{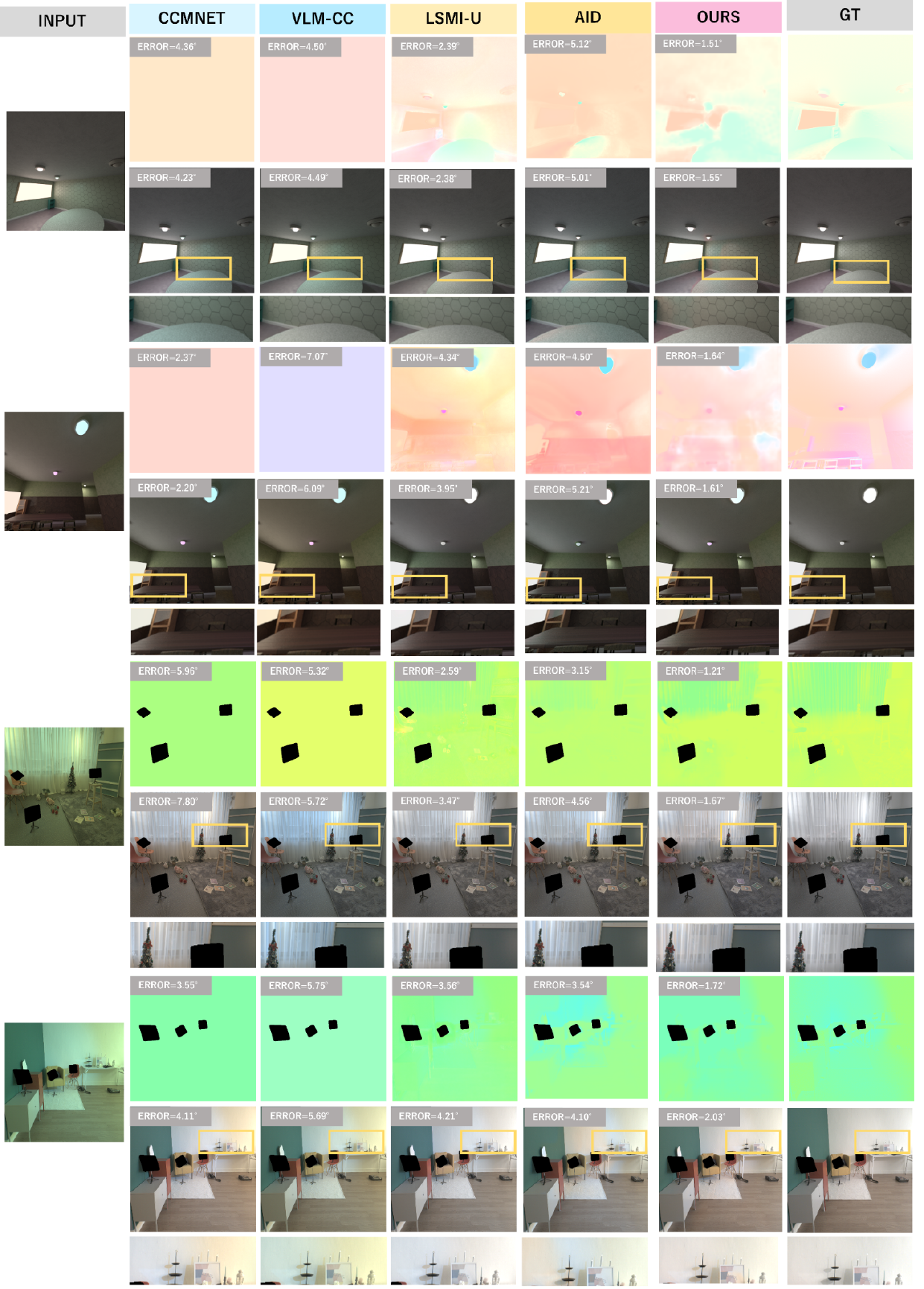}
    \vspace{-3mm}
    \caption{
    \textbf{Qualitative comparison on Infinigen-Light and LSMI.}
    The first two groups are from Infinigen-Light dataset, and the last two are from LSMI dataset~\citep{kim2021lsmi}.
    }
    \label{fig:F4}
    \vspace{-4mm}
\end{figure}
 
\subsection{Recurrent Illumination Decomposition}
\label{sec:recurrent_wb}
 
RepViT-M1.1~\citep{wang2024repvit} with a lightweight FPN~\citep{lin2017fpn} extracts a shared feature map $F$ once per image (Fig.~\ref{fig:method}(D$_1$)). Starting from $L^{(0)}=\sum_i\alpha_i^{(0)}c_i^{(0)}$, the backend refines all candidates over three rounds (Fig.~\ref{fig:method}(D$_2$)):
\begin{equation}
    \big(\alpha_i^{(t)},c_i^{(t)}\big)
    =
    f_{\theta}\!\left(
        F,\mu_i,c_i^{(0)},\alpha_i^{(0)},\alpha_i^{(t-1)},c_i^{(t-1)},L^{(t-1)}
    \right),
    \qquad t\in\{1,2,3\},
    \label{eq:recurrent_update}
\end{equation}
where $f_{\theta}$ consists of a shared candidate refiner, a \emph{Weight Head} that predicts mixture weights, and a \emph{Color Head} that predicts bounded residual chromaticity updates. All parameters are shared across candidates and rounds. Each round recomposes the illumination and the white-balanced image (Fig.~\ref{fig:method}(D$_3$)):
\begin{equation}
    L^{(t)}(p)
    =
    \sum_i \alpha_i^{(t)}(p)\,c_i^{(t)},
    \qquad
    R^{(t)}(p)
    =
    \frac{I(p)}{L^{(t)}(p)+\epsilon}.
    \label{eq:recurrent_composition}
\end{equation}
Because this composition is differentiable, the losses on $L^{(t)}$ and $R^{(t)}$ train both heads without matching candidates to annotated sources.
 
\subsection{Supervision and Losses}
\label{sec:loss}
 
AskLight is trained in two stages: the VLM is first optimized with $\mathcal{L}_{\text{VLM}}$ and then frozen, after which the recurrent backend is optimized with $\mathcal{L}_{\text{WB}}$. No gradient flows from $\mathcal{L}_{\text{WB}}$ to the VLM.
 
\noindent\textbf{Region labels.}
Task~2 labels are built from the ground-truth contribution maps and are used only for training. For each active source $m$, we threshold $\alpha_m^\star$ to obtain a region $G_m$ and, over valid pixels, select the MIRF region with the largest Dice overlap~\citep{dice1945measures}:
\begin{equation}
k_m^\star
=
\arg\max_k
\frac{2|G_m\cap M_k|}
{|G_m|+|M_k|+\epsilon},
\label{eq:dice_association}
\end{equation}

\noindent\textbf{VLM loss.}
Each task is trained with token-level cross-entropy over its target JSON answer $y_q^\star$:
\begin{equation}
  \mathcal{L}_q = -\frac{1}{T_q}\sum_{u=1}^{T_q}
  \log p_\phi\!\left(y^\star_{q,u}\mid \mathbf{Z}_q,\, y^\star_{q,<u}\right),
  \quad q\in\{\text{status}, \text{region}\}\ \text{for Task~1 and Task~2},
  \label{eq:vlm_loss}
\end{equation}
where $\mathbf{Z}_q$ denotes the images and text prompt given to task $q$ (Sec.~\ref{sec:vlm_reasoning}), $T_q$ is the number of answer tokens, and $p_\phi$ is the predicted token probability; image, prompt, and padding tokens are excluded. On Infinigen-Light, we first train Task~1 with $\mathcal{L}_{\text{status}}$, then Task~2 from its checkpoint with $\mathcal{L}_{\text{region}}$, and finally jointly minimize $\mathcal{L}_{\text{VLM}} = \mathcal{L}_{\text{status}} + \mathcal{L}_{\text{region}}$.
 
\noindent\textbf{White-balance loss.}
Each round $t$ is supervised on both the illumination field and the white-balanced image:
\begin{equation}
  \mathcal{L}^{(t)} = \sum_{Y\in\{L,R\}}
  \Big[ D_{\text{mse}}\big(Y^{(t)}, Y^\star\big) + \lambda_{\text{ang}}\, D_{\text{ang}}\big(Y^{(t)}, Y^\star\big) \Big],
  \label{eq:round_loss}
\end{equation}
where $D_{\text{mse}}$ averages over RGB channels and valid pixels, $D_{\text{ang}}$ is the angular error in radians averaged over valid pixels with nonzero RGB vectors, and $\lambda_{\text{ang}}=0.05$. Following RAFT~\citep{teed2020raft}, later rounds are emphasized with geometric weights:
\begin{equation}
  \mathcal{L}_{\text{WB}} =
  \dfrac{\sum_{t=1}^{3} \gamma^{\,3-t}\, \mathcal{L}^{(t)}}{\sum_{t=1}^{3} \gamma^{\,3-t}},
  \qquad \gamma = 0.8 .
  \label{eq:wb_loss}
\end{equation}

\section{Experiments}

\subsection{Experimental Setup}

\noindent\textbf{Datasets and metrics.}
We evaluate on Infinigen-Light, the Galaxy, Nikon, and Sony subsets of LSMI~\citep{kim2021lsmi} and their combination (All), and a mixed-illumination variant of MIIW~\citep{MIIW}. For Infinigen-Light, it contains 2,992 images from 672 scenes, split by scene into 2,096/450/446 images (471/101/100 scenes) for training, validation, and testing. For LSMI, we use the official camera-wise splits. For MIIW~\citep{MIIW}, since it provides single-illumination captures, we combine multiple illumination conditions of each photographed scene to construct mixed-illumination samples with corresponding targets, yielding 4,440 samples from 1,110 scenes with scene-disjoint splits (Appendix~\ref{app:experimental_details}). We report angular errors in degrees for the illumination field $L$ and the corrected image $R$, averaged over valid pixels per image and then over images; P25/P50/P75 summarize the per-image error distribution.

\noindent\textbf{Baselines.}
We compare with single-illuminant methods (C5~\citep{afifi2021c5}, CCMNet~\citep{kim2025ccmnet}, FC4~\citep{hu2017fc4}, GCC~\citep{Chang_2025_CVPR}, VLM-CC~\citep{li2026vlmcc}) and multi-illuminant methods (LSMI-U~\citep{kim2021lsmi}, AID~\citep{kim2024aid}). All baselines except GCC are retrained on the same splits; GCC uses its public pretrained models. Calibration targets are excluded from the inputs and supervision of all methods (Appendix~\ref{app:baseline_details}).

\noindent\textbf{Implementation.}
We first train InternVL3-8B on Infinigen-Light with supervised Task~1 and Task~2 learning. From this checkpoint, we separately adapt the VLM to LSMI and MIIW for three epochs. Since these datasets lack complete source-level annotations, LSMI adaptation supervises only Task~2, whereas MIIW adaptation additionally supervises Task~1 under an all-hidden formulation. Ours (Inf.) uses the Infinigen-Light checkpoint, and Ours (LSMI) and Ours (MIIW) use the corresponding adapted checkpoints. Ours (LSMI) models share the LSMI-adapted VLM but use independently trained backends. The VLM is frozen during all downstream training, and only the recurrent illumination decomposition network is optimized. Each backend takes $512\times512$ linear RGB inputs, performs three refinement rounds, and is trained with AdamW for 100 epochs with batch size 4. Further  details are provided in Appendix~\ref{app:experimental_details}.

\newsavebox{\AskLightTwoTablesBox}

\begin{table}[p]
\centering

\begin{lrbox}{\AskLightTwoTablesBox}%
\begin{minipage}{\linewidth}

\begin{minipage}{\linewidth}
\centering
\caption{
Angular errors on \dataset{} and LSMI~\citep{kim2021lsmi}.
``All'' denotes the combination of the Galaxy, Nikon, and Sony subsets.
P25/P50/P75 denote per-image error percentiles. \colorbox{bestrose}{\textbf{Best}} and \colorbox{secondpink}{second-best} results are highlighted.
}
\label{tab:lsmi_results}
\label{tab:method_comparison}

\footnotesize
\setlength{\tabcolsep}{3.5pt}
\renewcommand{\arraystretch}{1.3}

\resizebox{\linewidth}{!}{%
\begin{tabular}{ll l rrrrrrrr}
\toprule
\multirow{2}{*}{Dataset} & \multirow{2}{*}{Subset} & \multirow{2}{*}{Method} & \multicolumn{4}{c}{L error ($^\circ$)} & \multicolumn{4}{c}{R error ($^\circ$)} \\
\cmidrule(lr){4-7}\cmidrule(lr){8-11}
 & & & Mean$\downarrow$ & P25$\downarrow$ & P50$\downarrow$ & P75$\downarrow$ & Mean$\downarrow$ & P25$\downarrow$ & P50$\downarrow$ & P75$\downarrow$ \\
\midrule

\multirow{8}{*}{Infinigen-Light} & -- & C5~{\scriptsize (Afifi et al., 2021)} & 5.154 & 3.042 & 4.494 & 6.605 & 5.034 & 2.990 & 4.376 & 6.565 \\
 & & CCMNet~{\scriptsize (Kim et al., 2025)} & 5.386 & 3.229 & 4.886 & 7.181 & 5.256 & 3.173 & 4.751 & 7.082 \\
 & & FC4~{\scriptsize (Hu et al., 2017)} & \thirdresult{4.638} & \thirdresult{3.010} & \thirdresult{4.206} & \thirdresult{5.899} & \thirdresult{4.560} & \thirdresult{2.914} & \thirdresult{4.132} & \thirdresult{5.809} \\
 & & GCC (Gehler)~{\scriptsize (Chang et al., 2025)} & 5.111 & 3.357 & 4.803 & 6.369 & 4.983 & 3.190 & 4.683 & 6.258 \\
 & & AID~{\scriptsize (Kim et al., 2024)}
 & 5.313 & 3.259 & 4.937 & 6.829
 & 5.142 & 3.127 & 4.763 & 6.656 \\
 & & LSMI-U~{\scriptsize (Kim et al., 2021)} & \secondresult{4.365} & \secondresult{2.525} & \secondresult{3.979} & \secondresult{5.597} & \secondresult{4.217} & \secondresult{2.592} & \secondresult{3.863} & \secondresult{5.258} \\
 & & \textbf{Ours (Inf.)} & \bestresult{3.935} & \bestresult{2.399} & \bestresult{3.484} & \bestresult{4.930} & \bestresult{3.888} & \bestresult{2.311} & \bestresult{3.390} & \bestresult{4.890} \\
\midrule

\multirow{32}{*}{LSMI} & \multirow{8}{*}{Galaxy} & C5~{\scriptsize (Afifi et al., 2021)} & 2.361 & \secondresult{0.783} & \thirdresult{1.746} & 3.199 & 3.179 & \bestresult{1.304} & 2.707 & 4.329 \\
 & & CCMNet~{\scriptsize (Kim et al., 2025)} & 2.421 & \bestresult{0.756} & \bestresult{1.684} & 3.304 & 3.245 & \secondresult{1.307} & 2.536 & 4.444 \\
 & & FC4~{\scriptsize (Hu et al., 2017)} & \secondresult{2.303} & \thirdresult{1.013} & \secondresult{1.733} & \thirdresult{2.932} & \thirdresult{3.059} & 1.662 & \thirdresult{2.502} & \thirdresult{4.081} \\
 & & GCC (Gehler)~{\scriptsize (Chang et al., 2025)} & 2.915 & 1.386 & 2.343 & 3.847 & 3.578 & 1.958 & 3.035 & 4.710 \\
  & & AID~{\scriptsize (Kim et al., 2024)}
 & \thirdresult{2.337}  & 1.112 & 1.914 & \secondresult{2.732}
 & 3.134 & 1.663 & 2.652 & \thirdresult{3.947} \\
 & & VLM-CC~{\scriptsize (Li et al., 2026)} & 3.508 & 1.667 & 2.994 & 4.557 & 4.339 & 1.974 & 3.755 & 5.897 \\
 & & LSMI-U~{\scriptsize (Kim et al., 2021)} & 2.571 & 1.480 & 2.241 & 3.331 & \secondresult{2.589} & 1.373 & \bestresult{2.210} & \secondresult{3.343} \\
 & & \textbf{Ours (LSMI)} & \bestresult{2.061} & 1.092 & 1.759 & \bestresult{2.675} & \bestresult{2.542} & \thirdresult{1.371} & \secondresult{2.225} & \bestresult{3.319} \\
\cline{2-11}

 & \multirow{8}{*}{Nikon} & C5~{\scriptsize (Afifi et al., 2021)} & 2.748 & 1.302 & 2.335 & 3.674 & 3.281 & 1.512 & 2.862 & 4.437 \\
 & & CCMNet~{\scriptsize (Kim et al., 2025)} & \thirdresult{2.326} & \bestresult{0.852} & \thirdresult{1.737} & 3.392 & 2.806 & \bestresult{1.066} & 2.194 & 4.200 \\
 & & FC4~{\scriptsize (Hu et al., 2017)} & \secondresult{2.233} & \thirdresult{0.947} & 1.742 & 3.147 & \thirdresult{2.657} & 1.203 & 2.231 & \thirdresult{3.695} \\
 & & GCC (Gehler)~{\scriptsize (Chang et al., 2025)} & 3.143 & 1.756 & 2.859 & 4.073 & 3.718 & 2.075 & 3.367 & 5.093 \\
  & & AID~{\scriptsize (Kim et al., 2024)}
 & 2.645 & 0.909
 & \bestresult{1.629}   & \secondresult{2.864}
 & 3.189 & \secondresult{1.078}
 & \secondresult{2.167} & 3.901 \\
 & & VLM-CC~{\scriptsize (Li et al., 2026)} & 2.802 & 1.024 & 2.342 & 3.705 & 3.299 & 1.211 & 2.942 & 4.666 \\
 & & LSMI-U~{\scriptsize (Kim et al., 2021)} & \thirdresult{2.237} & 1.123 & 1.920 & \thirdresult{2.890} & \secondresult{2.545} & 1.254 & \thirdresult{2.188} & \secondresult{3.411} \\
 & & \textbf{Ours (LSMI)} & \bestresult{1.954} & \secondresult{0.853} & \secondresult{1.658} & \bestresult{2.552} & \bestresult{2.368} & \thirdresult{1.160} & \bestresult{2.032} & \bestresult{3.183} \\
\cline{2-11}

 & \multirow{8}{*}{Sony} & C5~{\scriptsize (Afifi et al., 2021)} & 2.426 & \thirdresult{0.837} & 1.948 & 3.419 & 3.191 & 1.266 & 2.711 & 4.590 \\
 & & CCMNet~{\scriptsize (Kim et al., 2025)} & 2.286 & \bestresult{0.703} & \thirdresult{1.808} & 3.335 & 2.972 & \bestresult{1.005} & 2.576 & 4.454 \\
 & & FC4~{\scriptsize (Hu et al., 2017)} & 2.341 & 1.007 & 1.923 & 3.114 & 3.047 & 1.353 & 2.683 & 4.232 \\
 & & GCC (Gehler)~{\scriptsize (Chang et al., 2025)} & 3.214 & 1.891 & 2.855 & 4.185 & 3.927 & 2.210 & 3.646 & 5.247 \\
 & & AID~{\scriptsize (Kim et al., 2024)}
 & \bestresult{1.891} & 0.848 & \bestresult{1.568} & \secondresult{2.686}
 & \thirdresult{2.559}  & \thirdresult{1.232}
 & \secondresult{2.216} & \thirdresult{3.601} \\
 & & VLM-CC~{\scriptsize (Li et al., 2026)} & 2.922 & 1.469 & 2.380 & 3.804 & 3.613 & 1.844 & 3.184 & 4.817 \\
 & & LSMI-U~{\scriptsize (Kim et al., 2021)} & \thirdresult{2.146} & 1.348 & 1.999 & \bestresult{2.606} & \bestresult{2.425} & 1.477 & \bestresult{2.212} & \bestresult{3.066} \\
 & & \textbf{Ours (LSMI)} & \secondresult{1.986} & \secondresult{0.830} & \secondresult{1.780} & \thirdresult{2.799} & \secondresult{2.525} & \secondresult{1.062} & \thirdresult{2.282} & \secondresult{3.578} \\
\cline{2-11}

 & \multirow{8}{*}{All} & C5~{\scriptsize (Afifi et al., 2021)} & \secondresult{2.171} & \bestresult{0.658} & \thirdresult{1.682} & 3.089 & \thirdresult{2.849} & \secondresult{1.015} & 2.359 & 4.187 \\
 & & CCMNet~{\scriptsize (Kim et al., 2025)} & 2.305 & \secondresult{0.768} & 1.773 & 3.292 & 2.991 & \thirdresult{1.149} & 2.560 & 4.290 \\
 & & FC4~{\scriptsize (Hu et al., 2017)} & \thirdresult{2.202} & 0.808 & 1.723 & \thirdresult{2.946} & 2.869 & 1.204 & 2.393 & \thirdresult{3.929} \\
 & & GCC (Gehler)~{\scriptsize (Chang et al., 2025)} & 3.037 & 1.616 & 2.570 & 4.009 & 3.647 & 1.891 & 3.154 & 5.025 \\
 & & AID~{\scriptsize (Kim et al., 2024)}
 & 2.353 & 0.860
 & \secondresult{1.520} & \secondresult{2.908}
 & 3.014 & 1.246
 & \thirdresult{2.195}  & \ 3.956 \\
 & & VLM-CC~{\scriptsize (Li et al., 2026)}
 & 3.385 & 1.831 & 2.840 & 4.210
 & 3.846 & 2.048 & 3.286 & 5.018 \\
 & & LSMI-U~{\scriptsize (Kim et al., 2021)} & 2.340 & 1.410 & 2.039 & 3.021 & \secondresult{2.524} & 1.428 & \secondresult{2.171} & \secondresult{3.285} \\
 & & \textbf{Ours (LSMI)} & \bestresult{1.806} & \thirdresult{0.785} & \bestresult{1.494} & \bestresult{2.444} & \bestresult{2.252} & \bestresult{1.010} & \bestresult{1.883} & \bestresult{3.030} \\

\bottomrule
\end{tabular}%
}
\vspace{-3mm}
\end{minipage}

\par\vspace{12pt}

\begin{minipage}{\linewidth}
\centering
\caption{Comparison of different VLM backbones across various metrics on Task 1 and Task 2.}
\label{tab:vlm_backbone}

\small
\setlength{\tabcolsep}{2.8pt}
\renewcommand{\arraystretch}{1.15}

\resizebox{\linewidth}{!}{%
\begin{tabular}{lccccccccc}
\toprule

\multirow{2}{*}{\textbf{VLM Backbone}}
& \multicolumn{4}{c}{\textbf{Task1}}
& \multicolumn{5}{c}{\textbf{Task2}} \\

\cmidrule(lr){2-5}
\cmidrule(lr){6-10}

& \textbf{Status}
& \textbf{F1}
& \textbf{Img Acc.}
& \textbf{Src Acc.}
& \textbf{Region Acc.}
& \textbf{GT Rec.}
& \textbf{Img Acc.}
& \textbf{Src Acc.}
& \shortstack{\textbf{T2 Per-region}\\\textbf{Count Acc.}} \\

\midrule

Qwen2.5-VL-3B
& 93.40 & 87.80 & 24.66 & 68.28
& 51.41 & 44.21 & 48.21 & 84.98
& 56.92 \\

Qwen2.5-VL-7B
& 92.85 & 85.33 & 25.11 & 68.54
& 53.70 & 44.34 & 41.93 & 81.36
& 56.65 \\

InternVL3-2B
& 93.22 & 85.36 & \textbf{26.46} & 68.80
& 58.30 & 50.23 & 54.48 & 86.15
& 59.49 \\

\midrule

\textbf{InternVL3-8B (Ours)}
& \textbf{94.50}
& \textbf{89.01}
& 24.89
& \textbf{69.26}
& \textbf{63.38}
& \textbf{58.71}
& \textbf{69.73}
& \textbf{92.69}
& \textbf{63.60} \\

\bottomrule
\end{tabular}
}
\end{minipage}

\end{minipage}%
\end{lrbox}
\ifdim\dimexpr\ht\AskLightTwoTablesBox+\dp\AskLightTwoTablesBox\relax>0.96\textheight
    \resizebox*{!}{0.96\textheight}{%
        \usebox{\AskLightTwoTablesBox}%
    }%
\else
    \usebox{\AskLightTwoTablesBox}%
\fi

\end{table}

\subsection{White Balance Results}

\begin{table*}[t]
\centering

\caption{Composed illumination and source weight-map errors
on Infinigen-Light and LSMI-All. Lower is better.}

\label{tab:composed_source_errors}

\small
\setlength{\tabcolsep}{5pt}
\renewcommand{\arraystretch}{1.15}

\resizebox{0.95\textwidth}{!}{%
\begin{tabular}{@{}lcccc@{}}

\toprule

\textbf{Dataset}
&
\textbf{AIDSLOT L Mean ($^\circ$) $\downarrow$}
&
\textbf{AskLight L Mean ($^\circ$) $\downarrow$}
&
\textbf{AID MSE $\downarrow$}
&
\textbf{AskLight MSE $\downarrow$}
\\

\midrule

Infinigen-Light
&
5.311
&
\textbf{3.936}
&
0.08429
&
\textbf{0.07987}
\\

LSMI-All
&
2.353
&
\textbf{1.891}
&
\textbf{0.08935}
&
0.15809
\\

\bottomrule

\end{tabular}%
}

\end{table*}

\noindent\textbf{Quantitative results.}

Table~\ref{tab:lsmi_results} reports results on Infinigen-Light and LSMI~\citep{kim2021lsmi}.On Infinigen-Light (Table~1), AskLight ranks first on all eight metrics.
Compared with LSMI-U, the strongest baseline, AskLight reduces the mean angular error
for the illumination field $L$ from $4.365^\circ$ to $3.935^\circ$ (9.9\%) and for the
corrected image $R$ from $4.217^\circ$ to $3.888^\circ$ (7.8\%).
The 75th-percentile $L$ error also decreases from $5.597^\circ$ to $4.930^\circ$.

On LSMI, we report camera-specific results for Galaxy, Nikon, and Sony,
as well as results for a model trained jointly on data from all three cameras (LSMI-All).
AskLight achieves the lowest mean $L$ and $R$ errors on both Galaxy and Nikon.
Its mean $L$ errors are $2.061^\circ$ on Galaxy and $1.954^\circ$ on Nikon,
reductions of 10.5\% and 12.5\% relative to FC4, respectively.
On Sony, AskLight ranks second on six of the eight metrics, including mean $L$ error
($1.986^\circ$) and mean $R$ error ($2.525^\circ$).
On LSMI-All, AskLight ranks first on seven of the eight metrics. Its mean $L$ error
($1.806^\circ$) is 16.8\% lower than that of C5 ($2.171^\circ$), and its mean $R$ error
($2.252^\circ$) is 10.8\% lower than that of LSMI-U ($2.524^\circ$).
AskLight also achieves the lowest mean $L$ and $R$ errors on mixed-illumination MIIW
(Table~\ref{tab:miiw_mean_error}).

In table \ref{tab:composed_source_errors},we can see Asklight achieves lower composed illumination angular
errors than AIDSLOT on both datasets, reducing the L Mean
from 5.311$^\circ$ to 3.936$^\circ$ on Infinigen-Light
and from 2.353$^\circ$ to 1.891$^\circ$ on LSMI-All.
For source weight maps, AskLight obtains a lower MSE
than AID on Infinigen-Light (0.07987 vs. 0.08429),
while the MSE is higher on LSMI-All (0.15809 vs. 0.08935).
These results demonstrate that AskLight consistently
improves composed illumination estimation across both
datasets, although its source weight-map accuracy varies
across datasets. The two metrics provide complementary
evaluations of the final composed illumination and the
spatial contributions of individual light sources.

\noindent\textbf{Qualitative comparison.}
Fig.~\ref{fig:F4} shows that single-illuminant baselines produce uniform illumination maps and leave residual casts in regions lit by a different source, whereas AskLight recovers the boundaries between differently lit regions and yields corrected images closer to the ground truth. More qualitative results on LSMI, Infinigen-Light, and MIIW are provided in Figs.~\ref{fig:more_lsmi_infinigen} and~\ref{fig:more_miiw} in the supplementary material.

\begin{table}[t]
\centering
\begin{minipage}[t]{0.32\linewidth}
\vspace{0pt}
\centering
\caption{White balance performance on the \textbf{MIIW}~\citep{MIIW} dataset.}
\label{tab:miiw_mean_error}
\footnotesize
\setlength{\tabcolsep}{3pt}
\renewcommand{\arraystretch}{1.12}
\resizebox{\linewidth}{!}{%
\begin{tabular}{lcc}
\toprule
Method & $L$ ($^\circ$)$\downarrow$ & $R$ ($^\circ$)$\downarrow$ \\
\midrule
C5~{\scriptsize (Afifi et al., 2021)} & 2.830 & 2.950 \\
CCMNet~{\scriptsize (Kim et al., 2025)} & \thirdresult{2.770} & \thirdresult{2.920} \\
FC4~{\scriptsize (Hu et al., 2017)} & 2.820 & 3.030 \\
GCC~{\scriptsize (Chang et al., 2025)} & 3.850 & 4.270 \\
AID~{\scriptsize (Kim et al., 2024)} & 3.132 & 3.337 \\
VLM-CC~{\scriptsize (Li et al., 2026)} & \secondresult{2.730} & \secondresult{2.890} \\
LSMI-U~{\scriptsize (Kim et al., 2021)} & 2.930 & 2.990 \\
\textbf{Ours (MIIW)} & \bestresult{2.630} & \bestresult{2.820} \\
\bottomrule
\end{tabular}
}
\end{minipage}\hfill%
\begin{minipage}[t]{0.27\linewidth}
\vspace{0pt}
\centering
\caption{\textbf{Iteration ablation.}
Effects of training and inference rounds.}
\label{tab:iteration_ablation}
\footnotesize
\setlength{\tabcolsep}{3pt}
\renewcommand{\arraystretch}{1.12}
\resizebox{\linewidth}{!}{%
\begin{tabular}{@{}lccc@{}}
\toprule
\textbf{Setting}
& \textbf{Iters.}
& $L$ ($^\circ$)$\downarrow$
& $R$ ($^\circ$)$\downarrow$ \\
\midrule
Inference & 1 & 4.14 & 4.09 \\
Inference & 2 & 3.97 & 3.92 \\
\midrule
Training & 1 & 4.36 & 4.36 \\
Training & 2 & 3.98 & 3.94 \\
Training & 3 & 3.94 & 3.89 \\
\bottomrule
\end{tabular}%
}
\end{minipage}\hfill%
\begin{minipage}[t]{0.33\linewidth}
\vspace{0pt}
\centering
\caption{\textbf{Initialization ablation.}
Gray-Pixel (GP) clustering and region priors;
$N$: VLM-predicted source count.}
\label{tab:initialization_ablation}
\footnotesize
\setlength{\tabcolsep}{3pt}
\renewcommand{\arraystretch}{1.12}
\resizebox{\linewidth}{!}{%
\begin{tabular}{@{}lcc@{}}
\toprule
\textbf{Initialization}
& $L$ ($^\circ$)$\downarrow$
& $R$ ($^\circ$)$\downarrow$ \\
\midrule
$N$ + GP clustering & 4.07 & 4.00 \\
$N$ + region priors & 4.01 & 3.94 \\
\textbf{Ours (full)} & \textbf{3.94} & \textbf{3.89} \\
\bottomrule
\end{tabular}%
}
\end{minipage}
\vspace{-3mm}
\end{table}

\begin{table}[t]
\centering
\caption{Effect of source inputs and the
Stage D backbone on Infinigen-Light. Mean angular errors
(in degrees) are reported for illumination estimation (L)
and white balance (R); lower is better.}
\label{tab:stage_d_source_inputs}

\small
\setlength{\tabcolsep}{6pt}
\renewcommand{\arraystretch}{1.15}

\begin{tabular*}{\linewidth}
{@{\extracolsep{\fill}}lcccc@{}}

\toprule

\textbf{Stage D source input}
&
\shortstack{\textbf{RepViT}\\
\textbf{L ($^\circ$)} $\downarrow$}
&
\shortstack{\textbf{RepViT}\\
\textbf{R ($^\circ$)} $\downarrow$}
&
\shortstack{\textbf{ResNet-18}\\
\textbf{L ($^\circ$)} $\downarrow$}
&
\shortstack{\textbf{ResNet-18}\\
\textbf{R ($^\circ$)} $\downarrow$}
\\

\midrule

Gray-Pixel, fixed $N=3$
&
4.038
&
3.977
&
4.436
&
4.367
\\

Gray-Pixel, GT count
&
3.956
&
3.889
&
4.409
&
4.346
\\

Gray-Edge, estimated count
&
4.897
&
4.792
&
4.896
&
4.796
\\

ResNet-18 source classifier
&
4.033
&
3.977
&
4.418
&
4.347
\\

\textbf{AskLight}
&
\textbf{3.935}
&
\textbf{3.888}
&
\textbf{4.280}
&
\textbf{4.218}
\\

\bottomrule

\end{tabular*}
\end{table}

\subsection{Ablation Study}
\noindent\textbf{Ablation of different VLM backcones}

In Table \ref{tab:vlm_backbone}, \textbf{Status} measures how often a visible light source proposal is correctly classified as active, inactive, or invalid, and \textbf{F1} is the macro-average F1 score across these three states. For both tasks, \textbf{Img Acc.} measures how often the predicted active-source count is exactly correct for an image, and \textbf{Src Acc.} measures the fraction of all ground-truth active sources recovered. In Task 2, \textbf{Region Acc.} measures the fraction of matched sources assigned to the correct region, \textbf{GT Rec.} measures the fraction of all ground-truth active sources both recovered and correctly assigned, and \textbf{T2 Per-region Count Acc.} measures the fraction of regions with the exact active-source count. Our fine-tuned \textbf{InternVL3-8B} leads on eight of the nine metrics, including all five Task 2 metrics. It recovers \textbf{92.69\%} of active sources and predicts the exact count in \textbf{69.73\%} of images, outperforming the next-best backbone by \textbf{15.25 percentage points} on image-level count accuracy.

\noindent
\textbf{Source inputs to Stage D.}
We train each Stage D backend for 100 epochs using the same training schedule and keep each method's source inputs
fixed across the two backbones. The ResNet-18 source classifier replaces the upstream VLM-based source predictor, whereas the ResNet-18 backbone replaces RepViT in the
downstream feature extractor.

AskLight achieves lower mean L and R errors than all four alternative source-input controls with either backbone.
Compared with Gray-Pixel using the ground-truth source count, AskLight reduces the L/R errors by 0.021$^\circ$/0.001$^\circ$ with RepViT and 0.129$^\circ$/0.128$^\circ$ with ResNet-18.
Compared directly with the ResNet-18 source classifier,
the corresponding reductions are
0.098$^\circ$/0.089$^\circ$ and
0.138$^\circ$/0.129$^\circ$, respectively.
The improvements are consistently larger with the
ResNet-18 downstream backbone, indicating that
VLM-derived source inputs provide particularly valuable
guidance when the feature extraction capability is limited.

These results demonstrate the effectiveness of
AskLight's VLM-based source reasoning in providing
informative source inputs for Stage D, consistently
improving illumination estimation and white balance
across different downstream backbones.

\noindent\textbf{Refinement rounds.}
Table~\ref{tab:iteration_ablation} varies the number of refinement rounds with the VLM frozen. Training with more rounds steadily reduces the final illumination error ($4.36^\circ\rightarrow3.98^\circ\rightarrow3.94^\circ$). Moreover, the first-round output of the three-round model ($4.14^\circ$) is already better than a model trained with a single round ($4.36^\circ$), showing that multi-round supervision also improves intermediate states rather than merely adding inference steps.

\noindent\textbf{Candidate initialization.}
Table~\ref{tab:initialization_ablation} fixes the VLM-predicted source count and varies the initialization. Global Gray-Pixel clustering without region guidance yields $4.07^\circ$, and region priors alone yield $4.01^\circ$. Combining source-grounded colors with region-guided priors performs best ($3.94^\circ$), showing that source-to-region association provides a better starting point.

\section{Conclusion}

We presented AskLight for multi-illuminant white balance. Instead of treating illuminants as anonymous components, it asks a VLM which sources are active and where each one casts light, and uses these answers to initialize illumination decomposition. To train this reasoning, we built Infinigen-Light, which labels each source with its activity, visibility, and spatial influence. AskLight gives more accurate illumination estimates on both synthetic and real data. Future work will add source-level labels on real data, allow association with multiple regions, and speed up the reasoning stage.

\section*{AI Use Statement}

Generative AI tools were used to assist with manuscript preparation, including writing refinement, language editing, translation, literature search, reference verification, and code debugging. They were not used to generate experimental data or replace the authors' decisions in developing the proposed framework, conducting
experiments, and interpreting results. All AI-assisted content was reviewed and verified by the authors, who take full responsibility for the manuscript.

\section*{Acknowledgments}

This work is supported by a Start-up Grant from HKUST(GZ).
Cheng Wang is funded by the Royal Society ISPF International
Collaboration Award (ICA\textbackslash{}R2\textbackslash{}252130).

\bibliography{iclr2027_conference}
\bibliographystyle{iclr2027_conference}

\clearpage
\appendix

\section{Additional Details of Infinigen-Light Construction}
\label{app:infinigen_light}

\begin{figure*}[t]
    \centering
    \includegraphics[width=0.8\linewidth]{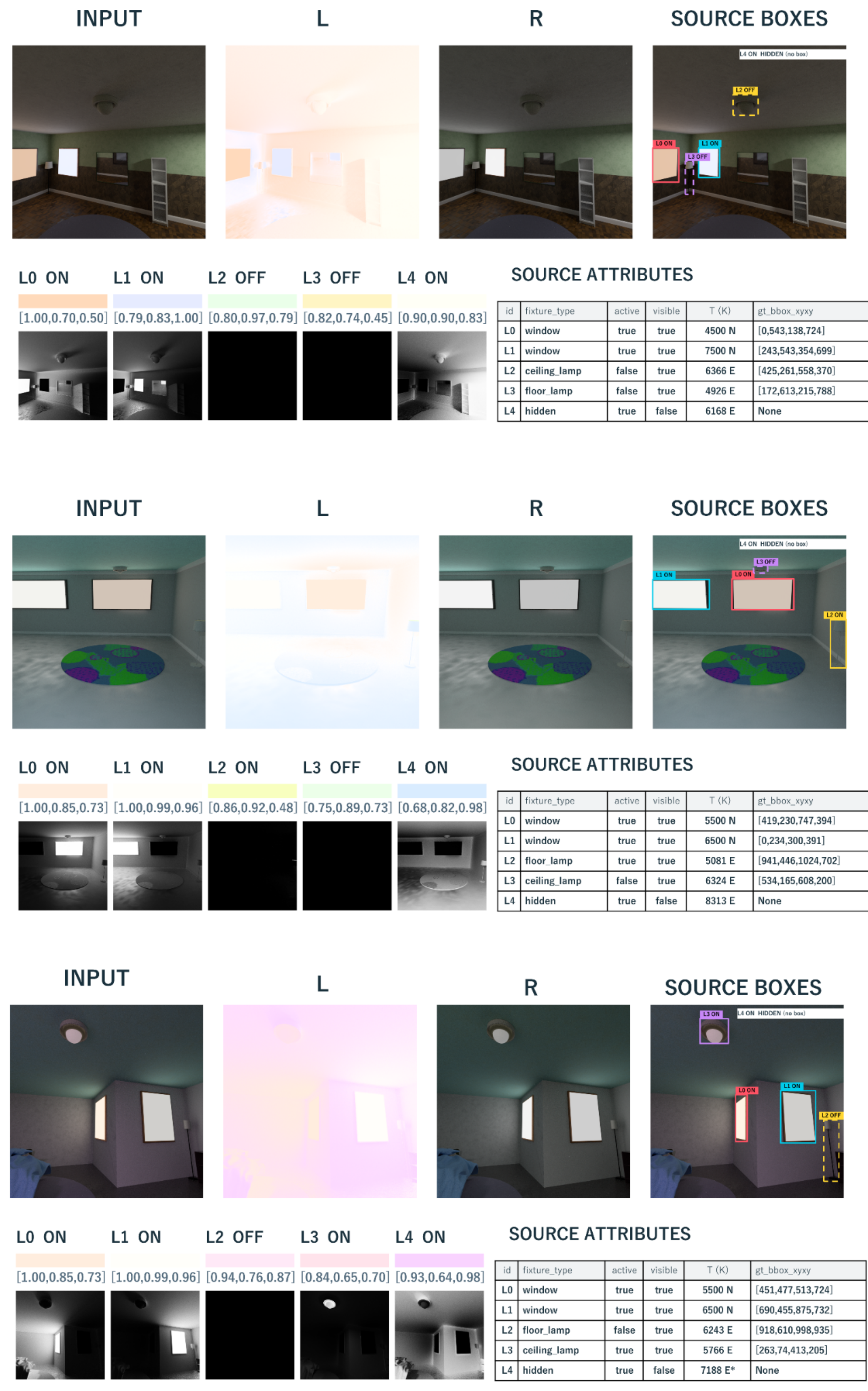}
    \caption{
    \textbf{Infinigen-Light dataset.}
    Infinigen-Light provides physically grounded multi-illuminant scenes with
    source-level supervision, including illumination maps, white-balanced images,
    and source attributes such as chromaticity, activity, and visibility.
    It explicitly models the gap between visible fixtures and active illuminants,
    where hidden sources can still contribute to scene illumination.
}
    \label{fig:infinigen_light_dataset}
\end{figure*}

As illustrated in Fig.~\ref{fig:infinigen_light_dataset}, 
Infinigen-Light provides source-level supervision beyond conventional 
illumination maps, enabling models to reason about the physical causes of 
spatially varying illumination. 
We next introduce the dataset construction and annotation details in depth.

\subsection{Scene and Source Configurations}

We generate bedrooms, living rooms, and dining rooms using Infinigen Indoors~\citep{infinigen2024indoors}, then apply our controlled source registration, color assignment, and rendering protocol. Each accepted camera view contains $3$--$5$ registered sources, including windows, ceiling lamps, floor lamps, and, in some scenes, one hidden source that illuminates the observed scene without being visible from the camera.

Each registered source groups a Blender light object and its associated emissive surface, such as a bulb surface or window panel, under one identity. The two components share their color
and activation state. Switching a source off sets its light energy and surface emission strength to zero while preserving its geometry and reflective material. An inactive source can therefore remain visible under illumination from other sources. Scene geometry, materials, camera parameters, and source positions remain fixed across lighting states; each source uses the same color and power whenever it is active. In retained lighting states, windows and hidden sources remain active, while other sources can be switched on or off. We select five states per scene without a hidden source and four with one. 

\subsection{Source Colors and Annotations}

Let $q_m^{\mathrm{raw}}$ denote the scene-linear RGB emission
color of source $m$. For non-window sources, including hidden sources, we independently sample
\begin{equation}
H\sim\mathcal{U}(0,1),\qquad
S\sim\mathcal{U}(0.02,0.38),\qquad
V\sim\mathcal{U}(0.90,1.00).
\label{eq:infinigen_hsv}
\end{equation}
We convert HSV to display-encoded sRGB and then decode it to scene-linear RGB. Window colors are obtained from nominal $4500$, $5500$, $6500$, or $7500$\. These templates provide controlled color
variation without spectral daylight simulation.
The renderer uses $q_m^{\mathrm{raw}}$.For illumination-target construction, we divide each source's linear-RGB color by its green-channel value:
\begin{equation}
q_m =
\left[
\frac{q_m^{\mathrm{raw},R}}{q_m^{\mathrm{raw},G}},
1,
\frac{q_m^{\mathrm{raw},B}}{q_m^{\mathrm{raw},G}}
\right]^\top.
\label{eq:infinigen_chromaticity}
\end{equation}

Each source has a persistent identity, type, position, emission parameters, linear-RGB color $q_m^{\mathrm{raw}}$, activity state, visibility annotation, and visible-source bounding box. Activity specifies whether the source emits light in the current state. Visibility records whether it is semantically visible from the selected camera. Bounding boxes are computed separately from object-index renders using the saved camera and geometry. Each box encloses the pixels where the complete registered lamp or window geometry is directly visible from the camera, including its emissive surface; sources with no such pixels receive a null box. The box localizes visible source geometry, whereas
$\alpha$ describes its spatial illumination contribution.

\subsection{Rendering and Target Construction}

We use Blender~4.2 and Cycles with unregistered lights, unregistered material emission, and environment emission disabled. For each registered source $m$, we render a scene-linear RGB
response $C_m$ with only that source active, using its assigned color $q_m^{\mathrm{raw}}$ and power. These source-isolated responses share the same scene geometry, materials, and camera, and are reused across lighting states. For each retained state, the observation $I$ is rendered directly with the selected sources emitting together.

Following the green-channel mixture estimation in LSMI~\citep{kim2021lsmi}, for each lighting state, we construct the contribution maps $\alpha$ from the source-isolated responses of its active sources. At each pixel, an active source's weight is its green-channel response divided by the summed green-channel responses of all active sources. Inactive sources receive zero weight. 

We construct the illumination target as
\begin{equation}
L=\sum_m\alpha_mq_m,
\label{eq:infinigen_illumination}
\end{equation}
where $\alpha \cdot q_m$ is the source-specific illumination component shown in the dataset figure.

The white-balanced reference is obtained by channel-wise division:
\begin{equation}
R=\frac{I}{L}.
\label{eq:infinigen_reference}
\end{equation}

\paragraph{Dataset statistics and rendering details.}
\dataset{} contains 672 indoor scenes with 2,992 rendered samples, including 
471 training scenes (2,096 images), 101 validation scenes (450 images), and 
100 test scenes (446 images). All images are rendered using Blender 4.2 with 
the Cycles CUDA renderer at $1024\times1024$ resolution and 128 SPP without 
denoising or adaptive sampling. The rendering is performed on four NVIDIA 
Tesla V100-SXM2 GPUs (16GB memory per GPU), with each task assigned to a 
single GPU and 16 CPU threads. The average rendering time is 13.3 seconds 
per input image, and approximately 50.7 seconds per sample including 
reference rendering, ground-truth generation, and validation.

\section{Additional Details of AskLight}

We use $m$ for annotated sources or illumination contributors, $j$ for Grounding DINO proposals $D_j$, $\ell$ for Gray-Pixel color seeds $P_\ell$, $k$ for MIRF illumination regions $M_k$, and $i$ for predicted illuminant candidates. We denote the numbers of detector proposals, retained illumination regions, and predicted candidates by $J$, $K$, and $N$, respectively. The number of annotated active contributors is denoted by $N_{\mathrm{gt}}$.

\subsection{Proposal and Illumination-Region Construction}
\label{app:region_construction}

\paragraph{Visible-source proposals.}
We use a frozen Grounding DINO~\citep{liu2024grounding} with the
Swin-T OGC checkpoint to locate potential visible sources in the RGB preview.

These proposals provide candidate locations for Task~1 to determine source validity and activity. We retain proposals with scores above $0.35$, apply non-maximum suppression with an IoU threshold of $0.5$, and assign identifiers $D_1,D_2,\ldots$ for VLM reference.

\paragraph{Gray-Pixel selection.}
We select Gray Pixels (GP) from the \(512\times512\) linear RGB image independently of detection and cluster their two-dimensional positions into five groups using K-means. Each group provides a spatial center and a color seed \(P_\ell\), computed by summing its linear RGB values and applying \(L_2\) normalization for angular comparisons. These five groups support coarse-region construction and should not be confused with the \(N\) source-grounded candidates initialized in Sec. 4.1. Candidate chromaticities used for illumination composition are normalized to \(G=1\).

\paragraph{Coarse illumination regions.}
We construct coarse illumination regions using a procedure inspired by the Multi-Illuminant Random Field (MIRF). Starting from the five GP color seeds and their spatial centers, we optimize illumination labels on a patch grid by jointly considering color agreement, spatial proximity, and pairwise smoothness. The labels are then refined using SLIC superpixels on linear RGB, and regions with identical labels are merged. We denote the resulting \(K\) regions by \(\{M_k\}_{k=1}^{K}\); their boundaries and identifiers form the region view. The region count \(K\) is distinct from the predicted candidate count \(N\), since multiple source hypotheses may be associated with the same region.

\subsection{Recurrent Refinement Details}
\label{app:recurrent_details}

\paragraph{Shared image features.}
RepViT-M1.1~\citep{wang2024repvit} and a lightweight FPN
\citep{lin2017fpn} extract a shared feature representation $F$ once per
image. The multi-scale features are fused through the FPN to provide
spatially detailed representations for candidate refinement. We fine-tune
the backbone while keeping BatchNorm running statistics fixed. The input
image remains in linear RGB space for reconstruction.

\paragraph{Candidate refiner.}
For each predicted illuminant candidate $i$, we construct a Gaussian center
map from its spatial center $\mu_i$. At each refinement round, the candidate
refiner receives the shared feature map, spatial center prior, initial
weight prior $\alpha_i^0$, previous weight estimate $\alpha_i^{t-1}$, the initial candidate chromaticity $(c_i^{(0)})$, previous illumination estimate $L^{t-1}$, and previous candidate color $c_i^{t-1}$.

The refiner predicts spatial weight logits and chromaticity updates for each candidate through the Weight Head and Color Head, respectively. All refiner and head parameters are shared across candidates and refinement rounds. After incorporating the prior term in Eq. (12), the weight logits are normalized using a softmax across valid candidates at each pixel.

\paragraph{Weight and color updates.}
The Weight Head predicts a spatial logit map \(u_i^{(t)}(p)\) for each candidate. We add a log-prior term derived from the initial and previous mixture weights, and apply a softmax across candidates at each pixel:

\begin{equation}
\alpha_i^{(t)}(p)
=
\operatorname{softmax}_{i}
\left[
u_i^{(t)}(p)
+
0.1\log
\left(
\frac{\alpha_i^{(0)}(p)+\alpha_i^{(t-1)}(p)}{2}
+\epsilon
\right)
\right].
\end{equation}

Padded candidates are excluded from the normalization and assigned zero weight. The Color Head predicts update parameters \(\delta_{i,h}^{(t)}\) for the red and blue chromaticity components:

\begin{equation}
c_{i,h}^{(t)}
=
c_{i,h}^{(t-1)}
\exp\!\left(0.4\tanh\delta_{i,h}^{(t)}\right),
\qquad h\in\{R,B\},
\qquad c_{i,G}^{(t)}=1.
\end{equation}

Thus, the log-chromaticity increment is bounded at each round, and positive initial red and blue components remain positive throughout refinement. The green component remains fixed at one.

\paragraph{Reconstruction and supervision.}
After each refinement round, we reconstruct \(L^{(t)}\) and \(R^{(t)}\) using Eq. (3). The recurrent refiner and prediction heads share parameters across candidates and refinement rounds, and gradients propagate through the recurrent states. The VLM is frozen before backend training, and the initial candidate colors and spatial priors are generated from its fixed predictions.
The losses in Eqs. (6)–(7) supervise the composed illumination field and the white-balanced output, without explicit matching between predicted candidates and annotated sources. Losses are averaged over valid pixels within each image and then across images. Angular losses are computed in radians during training, whereas evaluation errors and the errors displayed in Fig. 6 are reported in degrees.

\begin{figure}[t]
    \centering
    \includegraphics[width=1.0\linewidth]{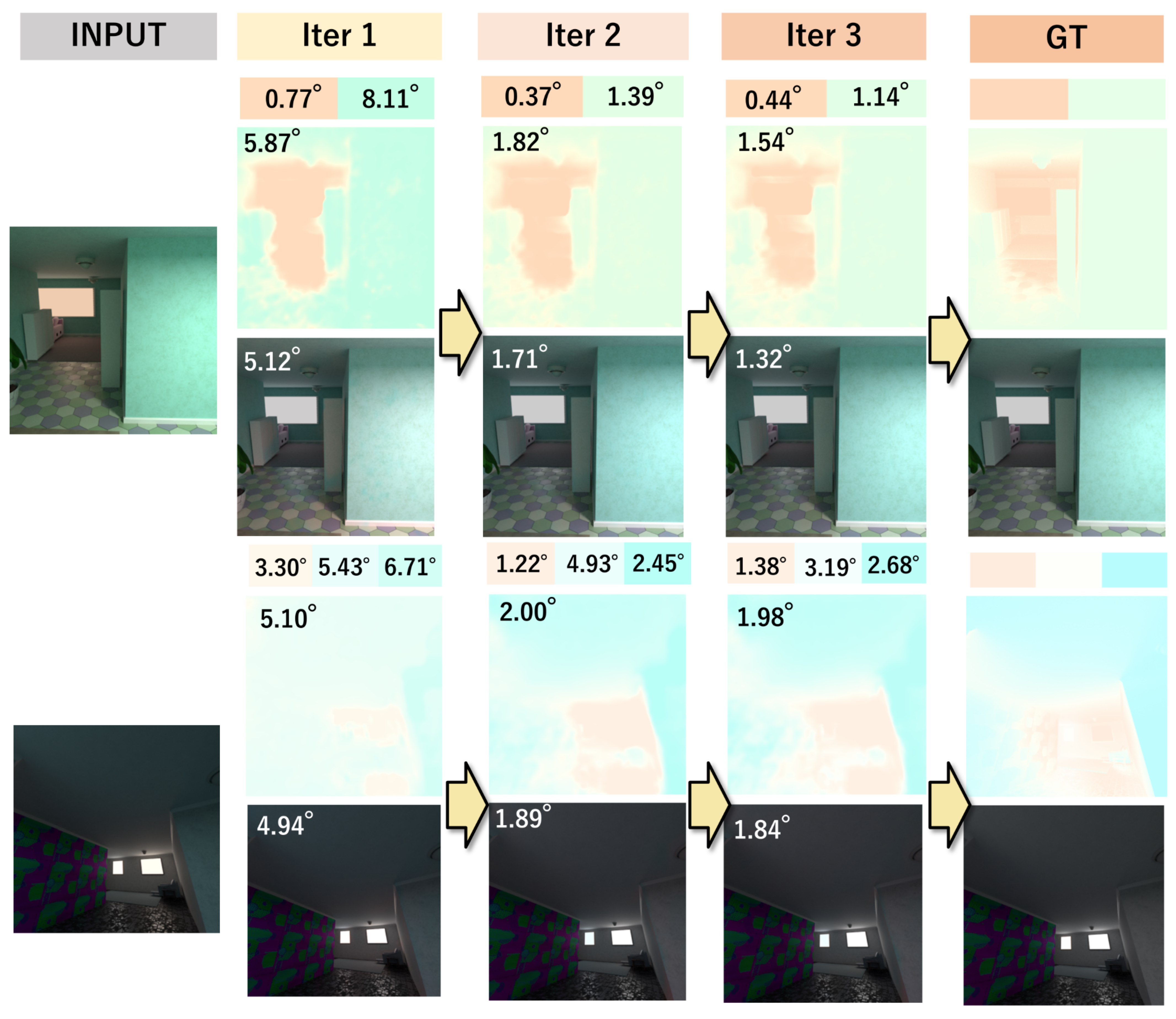}
    \caption{
    \textbf{Iterative refinement of the illumination estimation.}
    The downstream weight network progressively improves the estimated
    illumination through recurrent refinement. The numbers indicate the mean angular error ($^\circ$) at each iteration.
    }
    \label{fig:iteration_refinement}
\end{figure}

Figure~\ref{fig:iteration_refinement} illustrates the whole iterative refinement process. With the VLM prediction fixed, the downstream weight network progressively
reduces the illumination estimation error through recurrent optimization,
demonstrating the effectiveness of the proposed refinement strategy.

\section{Additional Experimental Details}
\label{app:experimental_details}

\subsection{Dataset Splits and MIIW Reconstruction}
\label{app:miiw_reconstruction}

For the camera-specific LSMI experiments, we use the official camera-wise
splits. The training/validation/test sample counts are
$1,740/498/250$ for Galaxy, $1,386/390/202$ for Nikon, and
$2,094/598/304$ for Sony. Each backend is trained and evaluated using its
corresponding camera split.

For MIIW evaluation, we construct a mixed-illumination reconstruction
protocol based on the MIIW dataset~\citep{MIIW}. Following
previous multi-illuminant white balance studies~\mbox{~\citep{kim2021lsmi,kim2024aid}},
we combine multiple illumination conditions within each scene to generate
single-, two-, and three-illuminant variants.

Specifically, each MIIW scene provides multiple illumination settings. We
select different combinations of these settings to synthesize mixed-
illumination observations while preserving the original scene content.
Each scene generates two single-illuminant variants, one two-illuminant
variant, and one three-illuminant variant. All variants from the same scene
are assigned to the same split to avoid scene-level leakage.

Our MIIW reconstruction contains 801/90/219 scenes for training,
validation, and test, resulting in 3,204/360/876 samples. The reconstructed
samples provide corresponding illumination targets and white-balanced
references for evaluating multi-illuminant white balance. Gray and chrome
sphere regions contained in MIIW scenes are masked during training and
evaluation to prevent models from exploiting calibration objects as image
cues.

\subsection{Adaptation on LSMI and MIIW}
\label{app:domain_adaptation}

After supervised training on Infinigen-Light, we further adapt the VLM to
LSMI and MIIW. Unlike Infinigen-Light, these real datasets do not provide
complete physical source-level annotations, including source identity,
visibility, and ACTIVE/INACTIVE states. However, both datasets provide
illumination-related supervision, which can be used to construct Task~2
targets.

For each dataset, InternVL3-8B is initialized from the Infinigen-Light-trained checkpoint and adapted for three epochs before being frozen for downstream white balance training. Adaptation retains the two-task reasoning pipeline described in Sec. 4.1: Task 1 predicts visible-proposal statuses, and Task 2 revises the source inventory and associates the retained hypotheses with illumination regions. The supervised tasks and training objectives differ between datasets, as detailed below.

\paragraph{LSMI adaptation.}
LSMI provides dense contribution maps without physical source identities. We represent each annotated contribution as an anonymous source for Task 2 supervision and associate it with a MIRF region. Here, an anonymous source is a supervision label and does not identify a physical lamp.

Since LSMI does not provide reliable ACTIVE/INACTIVE/INVALID labels for detected proposals, Task 1 receives no direct status supervision during adaptation. Its predictions are generated by the current VLM and used as context for Task 2. The adaptation objective is

\begin{equation}
\mathcal{L}_{\mathrm{LSMI}}
= \mathcal{L}_{\mathrm{region}},
\label{eq:lsmi_adaptation}
\end{equation}

where $\mathcal{L}_{\mathrm{region}}$ is the Task~2 answer-token
cross-entropy loss defined in Eq.~(5). Image, prompt, and padding
tokens are excluded from the loss.

\paragraph{MIIW adaptation.}
MIIW also lacks explicit physical source annotations.
In MIIW, illumination is provided by the reflected light captured
by light spheres rather than directly visible light sources.
To prevent the VLM from exploiting sphere appearance cues,
all light spheres are masked and inpainted before the images
are fed into the VLM.
Each illumination contributor is therefore treated as a
hidden-source hypothesis, and its dominant illumination region
is determined from the ground-truth contribution weights.

The Task~2 target is represented as
\begin{equation}
Y_2^{\mathrm{GT}}
= \left\{(H_m, M_{k_m^\star})\right\}_{m=1}^{N_{\mathrm{gt}}},
\label{eq:miiw_task2_target}
\end{equation}
where $H_m$ denotes a hidden-source hypothesis and
$M_{k_m^\star}$ denotes its associated illumination region.
The model does not receive the identity of the physical
light source producing this contribution.

For Task~1, we adopt an all-hidden formulation.
Since all illumination contributors are represented as hidden
sources, the ground-truth status labels of all detected proposals
are set to \textsc{inactive}:

\begin{equation}
Y_1^{\mathrm{GT}}
= \left\{D_j : \mathrm{INACTIVE}\right\}_{j=1}^{J}.
\label{eq:miiw_task1_target}
\end{equation}

MIIW adaptation jointly optimizes the Task~1 and Task~2
answer-token cross-entropy losses defined in Eq.~(5):
\begin{equation}
\mathcal{L}_{\mathrm{MIIW}}
= \mathcal{L}_{\mathrm{status}}
+ \mathcal{L}_{\mathrm{region}}.
\label{eq:miiw_adaptation}
\end{equation}

\subsection{Calibration-target handling}
\label{app:calibration_handling}

To prevent calibration objects from serving as input cues, their image regions are removed before model processing. We use the provided color-chart masks for LSMI and the annotated gray- and chrome-sphere masks for MIIW. The removed regions are inpainted for VLM inputs, and their pixels are excluded from downstream losses and evaluation. These calibration regions are also excluded from GP selection and backend feature aggregation. 

\subsection{Downstream Backend Optimization}
\label{app:backend_optimization}

All downstream illumination decomposition backends use the same training
configuration. Each backend is initialized from an ImageNet-pretrained
RepViT-M1.1, while the FPN and prediction modules are randomly initialized.
AdamW is used with a learning rate of $10^{-5}$ for the backbone and
$10^{-4}$ for the remaining modules, with weight decay $0.01$ and
gradient-norm clipping at $1$. All backends are trained for 100 epochs with
batch size 4, using a $5\%$ linear warm-up followed by cosine decay to $1\%$
of the initial learning rates.

We use FP16 mixed precision training without random geometric or color
augmentation. All results are obtained with a single random seed. During
backend optimization, VLM predictions are cached and fixed, and the
predicted candidate count is retained without replacing it with ground-truth
counts. The three-round recurrent loss is defined in the main paper,
and no additional supervision is applied to individual candidate colors or
mixture weights.

\subsection{Baseline Implementation Details}
\label{app:baseline_details}

All baselines follow the calibration-object handling protocol in Appendix C.3. Calibration-object image content is excluded from model inputs, and the corresponding pixels are excluded from training losses and evaluation. This exclusion does not apply to the calibration-derived annotations used to construct supervision targets.

We evaluate GCC\cite{Chang_2025_CVPR} using its publicly available pretrained models without additional fine-tuning. Among the available checkpoints, we select the one with the lowest illumination-field (\(L\)) angular error on the validation set and report its test performance as the GCC baseline.

For AID~\citep{kim2024aid}, the official implementation is not publicly
available. Therefore, we reproduce the method following the experimental
settings and training configurations described in the original paper. The
reproduced model is used as the comparison baseline under our evaluation
protocol.

\section{Additional Results}

\subsection{Additional Results and Analysis}

\begin{table}[t]
\centering
\caption{
\textbf{Image-level active-source recovery accuracy.}
Img Acc. is the percentage of test images for which all annotated
active sources are recovered under our dataset-specific evaluation
protocol. Ours uses task-adapted InternVL3-8B~\citep{zhu2025internvl3}.
Higher is better; bold indicates the best result for each test set.
}
\label{tab:active_source_recovery}

\small
\setlength{\tabcolsep}{6pt}
\renewcommand{\arraystretch}{1.12}

\begin{tabular*}{\linewidth}{@{\extracolsep{\fill}}lcc@{}}
\toprule
\textbf{Test set}
& \textbf{AID}~\citep{kim2024aid}
& \textbf{Ours (\asklight)} \\

\midrule

MIIW~\citep{MIIW}
& 55.82\%
& \textbf{67.12\%} \\

LSMI~\citep{kim2021lsmi}
& \textbf{75.13\%}
& 72.49\% \\

\dataset
& 23.77\%
& \textbf{69.73\%} \\

\bottomrule
\end{tabular*}
\end{table}

\paragraph{Image-level active-source recovery.}
Table~\ref{tab:active_source_recovery} compares our task-adapted VLM
with our reproduction of AID~\citep{kim2024aid}, evaluating
active-source recovery separately from final white balance accuracy.
For LSMI and reconstructed MIIW, the evaluation targets refer to
illumination contributors rather than identifiable physical sources,
consistent with Appendix~\ref{app:domain_adaptation}.
\asklight{} achieves 67.12\% on MIIW and 69.73\% on \dataset,
exceeding AID by 11.30 and 45.96 percentage points, respectively.
On LSMI (All), which combines the Galaxy, Nikon, and Sony subsets,
AID achieves 75.13\%, compared with 72.49\% for our method.


\subsubsection{VLM Backbone Comparison}

\noindent

We compare AskLight with three zero-shot VLMs on the
Infinigen-Light test set. Task 1 evaluates visible-source
status classification and source recovery, while Task 2
evaluates active-source recovery and region assignment.
Status Acc. measures correct classification as active,
inactive, or invalid, and Macro-F1 averages F1 across
these states. Img Acc. measures exact active-source
count accuracy per image, and Src Acc. measures the
fraction of ground-truth active sources recovered.
Region Acc. measures correct region assignment among
matched sources, GT Rec. measures the fraction of
ground-truth active sources both recovered and correctly
assigned, and Per-region Count Acc. measures exact
active-source count accuracy per region.

\begin{table*}[t]
\centering

\caption{Comparison of VLM backbones on Infinigen-Light
across Task 1 and Task 2. All values are percentages;
higher is better.}
\label{tab:vlm_comparison}

\setlength{\tabcolsep}{3.4pt}
\renewcommand{\arraystretch}{1.18}

\resizebox{0.98\textwidth}{!}{%
\begin{tabular}{@{}lccccccccc@{}}
\toprule

\textbf{Model}
& \multicolumn{4}{c}{\textbf{Task 1}}
& \multicolumn{5}{c}{\textbf{Task 2}} \\

\cmidrule(lr){2-5}
\cmidrule(l){6-10}

& \shortstack{\textbf{Status}\\
  \textbf{Acc.}}
& \shortstack{\textbf{Macro-}\\
  \textbf{F1}}
& \shortstack{\textbf{Img}\\
  \textbf{Acc.}}
& \shortstack{\textbf{Src}\\
  \textbf{Acc.}}
& \shortstack{\textbf{Region}\\
  \textbf{Acc.}}
& \shortstack{\textbf{GT}\\
  \textbf{Rec.}}
& \shortstack{\textbf{Img}\\
  \textbf{Acc.}}
& \shortstack{\textbf{Src}\\
  \textbf{Acc.}}
& \shortstack{\textbf{Per-region}\\
  \textbf{Count Acc.}} \\

\midrule

Qwen2.5-VL-7B (zero-shot)
& 53.63
& 32.32
& 20.40
& 56.12
& 19.98
& 11.39
& 23.32
& 57.02
& 37.01 \\

InternVL3-8B (zero-shot)
& 47.80
& 35.16
& 19.28
& 45.50
& 31.09
& 11.97
& 13.90
& 38.51
& 51.66 \\

GPT-6 Astra (zero-shot)
& \textbf{94.74}
& \textbf{92.55}
& 24.44
& 68.35
& 38.39
& 32.62
& 43.95
& 84.98
& 46.59 \\

\textbf{AskLight (fine-tuned)}
& 94.50
& 89.01
& \textbf{24.89}
& \textbf{69.26}
& \textbf{63.38}
& \textbf{58.71}
& \textbf{69.73}
& \textbf{92.69}
& \textbf{63.60}\\

\bottomrule
\end{tabular}%
}
\end{table*}

\noindent

As shown in Table~\ref{tab:vlm_comparison}, AskLight
achieves the best performance on seven of the nine
metrics, including all five Task 2 measures.
It recovers 92.69\% of ground-truth active sources,
predicts the exact source count in 69.73\% of images,
and correctly assigns 63.38\% of matched sources
to their regions.
Compared with the strongest zero-shot model on Task 2,
GPT-6 Astra,AskLight predicts the exact active-source count in 69.73\% of test images, compared with 43.95\% for zero-shot GPT-6 Astra, a gain of 25.78 percentage points
Although GPT-6 Astra performs better on Task 1 status
accuracy and macro-F1, AskLight is stronger on
source recovery and spatial localization, highlighting
the effectiveness of task-specific fine-tuning for
source reasoning.


\subsubsection{
Effect of Infinigen-Light Pretraining}

\noindent

We assess the effect of synthetic pretraining on
real-image source reasoning using the same 756-image
LSMI-All test set. We compare training only on LSMI
for three or six epochs with Infinigen-Light pretraining
followed by three epochs of LSMI fine-tuning.
Img Acc. and Per-region Count Acc. evaluate exact
source counts at the image and region levels,
respectively; Count MAE measures the mean absolute
error in source count.

\begin{table}[t]
\centering

{
\caption{Effect of Infinigen-Light pretraining on
756 LSMI-All test images.}
\label{tab:pretraining_lsmi}
}

\footnotesize
\setlength{\tabcolsep}{3pt}
\renewcommand{\arraystretch}{1.16}

\begin{tabular*}{\linewidth}
{@{}l@{\extracolsep{\fill}}ccc@{}}

\toprule

\textbf{VLM training}
&
\shortstack{
\textbf{Img}\\
\textbf{Acc.} $\uparrow$}
&
\shortstack{
\textbf{Per-region}\\
\textbf{Count Acc.} $\uparrow$}
&
\shortstack{
\textbf{Count}\\
\textbf{MAE} $\downarrow$}
\\

\midrule

LSMI only (3 epochs)
&
50.13\%
&
74.37\%
&
0.499
\\

\addlinespace[2pt]

LSMI only (6 epochs)
&
51.59\%
&
76.29\%
&
0.487
\\

\addlinespace[2pt]

\shortstack[l]{
Infinigen-Light pretrained\\
+ 3 LSMI epochs}
&
\textbf{72.49\%}
&
\textbf{80.26\%}
&
\textbf{0.279}
\\

\bottomrule

\end{tabular*}
\end{table}

\noindent

As shown in Table~\ref{tab:pretraining_lsmi},
Infinigen-Light pretraining improves image-level
exact-count accuracy from 50.13\% to 72.49\%
under the same three-epoch LSMI fine-tuning budget,
a gain of 22.36 percentage points.
Per-region count accuracy rises from 74.37\% to
80.26\%, while Count MAE decreases from 0.499
to 0.279. Even six epochs of LSMI-only training
achieve only 51.59\% image-level accuracy.
These results demonstrate that synthetic pretraining
provides useful source-reasoning knowledge that
transfers to real images beyond what is achieved
by extending LSMI-only training.


\subsection{More Qualitative Results}

\begin{figure}[t]
    \centering
    \includegraphics[width=\linewidth]{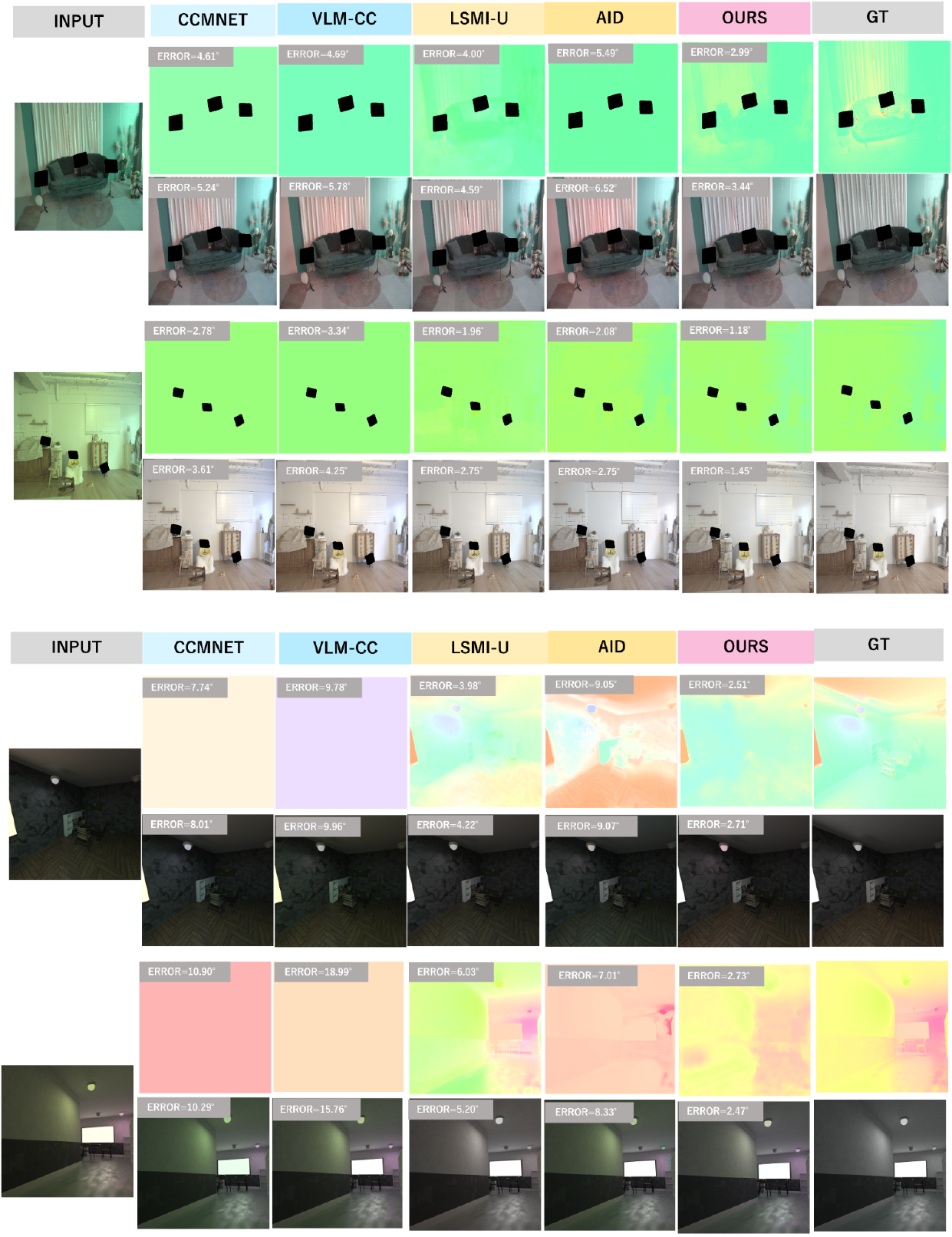}
    
    \caption{
    More visualization results on LSMI and Infinigen-Light.
    We visualize the estimated illumination maps and white-balanced results from different methods, showing that our approach better captures spatially varying illumination under complex multi-illuminant conditions. The first two groups correspond to LSMI, while the last two groups are from Infinigen-Light.
}
    
    \label{fig:more_lsmi_infinigen}
\end{figure}

\begin{figure}[t]
    \centering
    \includegraphics[width=\linewidth]{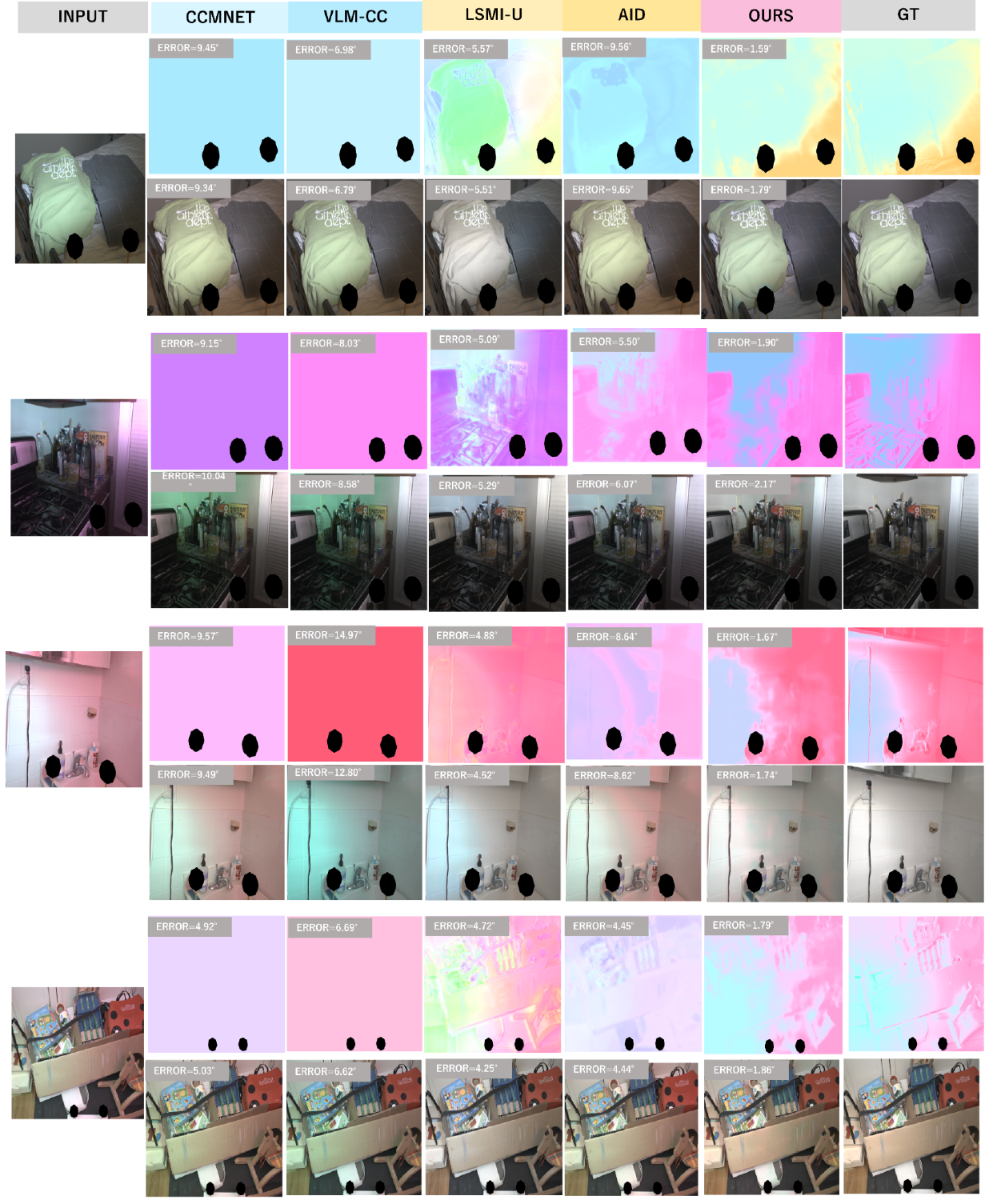}
    \caption{
    More Visualization Results on MIIW. We visualize the estimated illumination maps and white-balanced results from different methods, demonstrating that our approach produces more accurate spatially varying illumination estimation under complex multi-illuminant conditions.
    }
    \label{fig:more_miiw}
\end{figure}

We provide additional qualitative comparisons on LSMI~\citep{kim2021lsmi},
Infinigen-Light, and MIIW~\citep{MIIW} in
Figures~\ref{fig:more_lsmi_infinigen} and~\ref{fig:more_miiw}.
The compared methods often produce inaccurate illumination estimation under
complex multi-illuminant conditions, resulting in noticeable residual color
casts.
In contrast, our method consistently recovers spatially varying illumination
and generates white-balanced results closer to the ground truth.
These examples further demonstrate the effectiveness of VLM-guided source
reasoning and illumination refinement in challenging real and synthetic
scenarios.

\subsection{Behavior under Incorrect VLM Predictions}
\begin{figure*}[t]
    \centering
    \includegraphics[width=\linewidth]{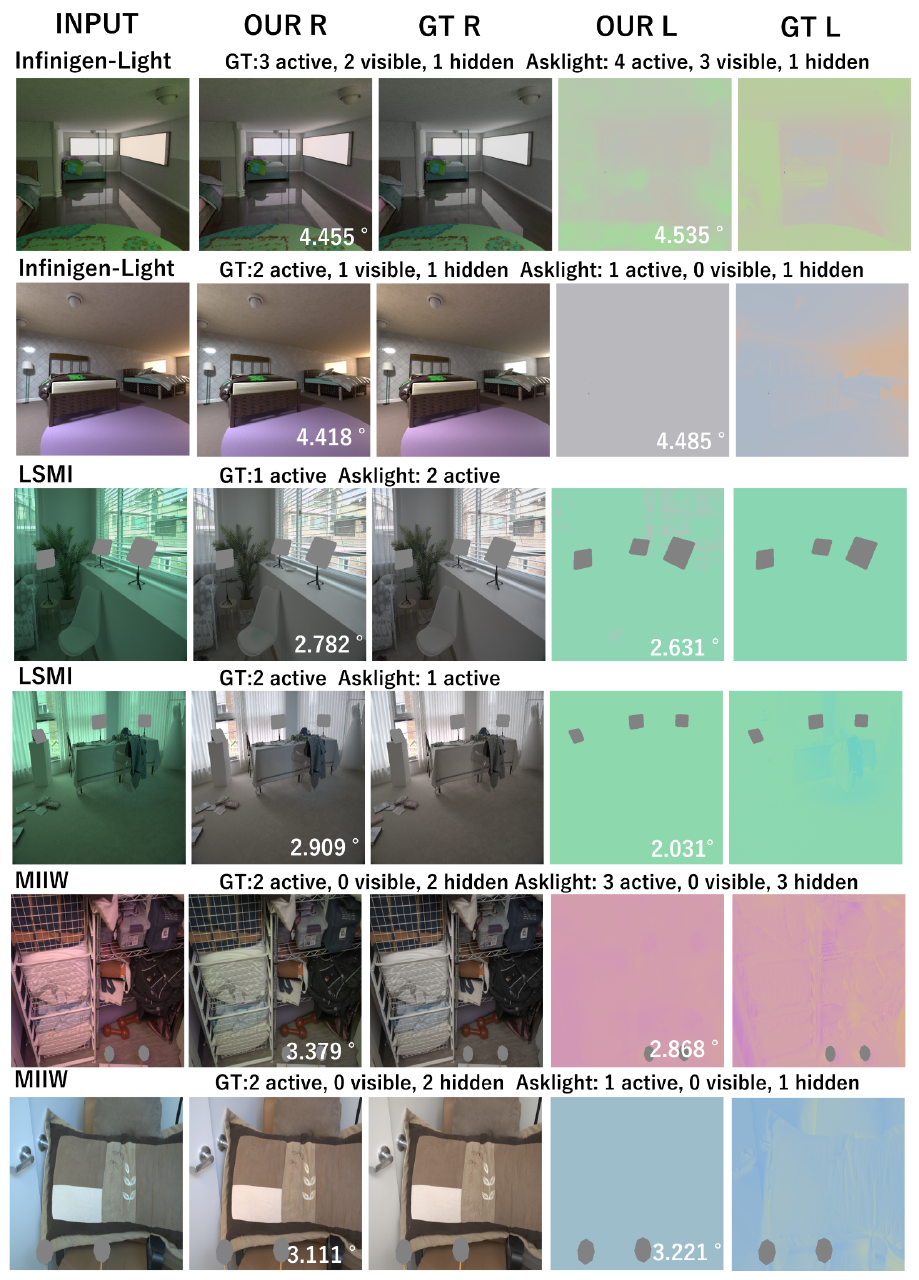}
    \caption{
   Qualitative failure cases of VLM-based active-illuminant prediction on Infinigen-Light, LSMI, and MIIW. From left to right: input, predicted reflectance (Our R), ground-truth reflectance (GT R), predicted illumination (Our L), and ground-truth illumination (GT L). Annotations indicate the ground-truth and predicted numbers of active illuminants, with visible/hidden counts where available. Values on Our R and Our L denote the mean angular errors (°) against GT R and GT L, respectively. 
    }
    \label{fig:vlm_failure_cases}
\end{figure*}

Although the VLM provides semantic guidance for active-illuminant identification, its predictions are not always correct. As illustrated in Fig.\ref{fig:vlm_failure_cases}, AskLight may both overestimate and underestimate the number of active illuminants across different datasets. For example, it predicts four active illuminants when only three are present in an Infinigen-Light scene, while in other cases, it identifies only one active illuminant when two are present. Such errors can occur particularly when light sources are occluded or visually ambiguous.

Despite these imperfect predictions, the downstream recurrent decomposition network can partially compensate for the errors by iteratively refining the chromaticities and spatial mixture weights of the retained candidates. In cases of overestimation, the network can assign small spatial weights to falsely activated candidates, reducing their influence on the final illumination estimate. Consequently, even when the predicted number of active illuminants is incorrect, the network can still preserve much of the scene texture in the reflectance maps and recover plausible illumination color patterns that partially match the ground truth.  However, this compensation is limited, especially when a true illuminant is incorrectly classified as inactive and excluded from the illumination mixture.

\end{document}